\documentclass[pdflatex,sn-apa]{sn-jnl}

\usepackage{graphicx}%
\usepackage{multirow}%
\usepackage{amsmath,amssymb,amsfonts}%
\usepackage{amsthm}%
\usepackage{mathrsfs}%
\usepackage[title]{appendix}%
\usepackage{xcolor}%
\usepackage{textcomp}%
\usepackage{manyfoot}%
\usepackage{booktabs}%
\usepackage{algorithm}%
\usepackage{algorithmicx}%
\usepackage{algpseudocode}%
\usepackage{listings}%
\usepackage{comment}

\usepackage{alltt} 
\usepackage{subcaption} 

\theoremstyle{thmstyleone}%
\theoremstyle{thmstyletwo}%

\theoremstyle{thmstylethree}%

\begin{document}

\title{
\centering
Early Depression Detection from
Social~Media~Hierarchical Post--Reply Threads
via~Longitudinal Conversational Graph Learning}


\author[1]{\fnm{Tu-Phuong} \sur{Mai}}\email{21020552@vnu.edu.vn}

\author[1]{\fnm{Phuong-Anh} \sur{Chu}}\email{23020324@vnu.edu.vn}

\author[1]{\fnm{Minh-Ha H.} \sur{Le}}\email{21020621@vnu.edu.vn}

\author[1]{\fnm{Duc-Luong} \sur{Tran}}\email{22021148@vnu.edu.vn}

\author[1,2,3]{\fnm{Duy-Cat} \sur{Can}}\email{duy-cat.can@chuv.ch}

\author[2,3]{\fnm{Oliver Y.} \sur{Ch\'en}}\email{olivery.chen@chuv.ch}

\author*[1]{\fnm{Hoang-Quynh} \sur{Le}}\email{lhquynh@vnu.edu.vn}

\affil[1]{\orgdiv{Falcuty of Information Technology}, \orgname{VNU University of Engineering and Technology}, \orgaddress{\street{144 Xuan Thuy}, \city{Hanoi}, 
\country{Vietnam}}}

\affil[2]{\orgdiv{Platform of Bioinformatics}, \orgname{Lausanne University Hospital},\\  \orgaddress{\street{Rue du Bugnon 21}, \city{1011 Lausanne}, 
\country{Switzerland}}}

\affil[3]{\orgdiv{Faculty of Biology and Medicine}, \orgname{University of Lausanne}, \\ \orgaddress{\street{Batiment Uniteque}, \city{1015 Lausanne}, 
\country{Switzerland}}}


\abstract{
Individuals with depression may post social media content that reveals hints of their depressive states, offering opportunities for early detection and timely intervention. However, this faces several challenges. 
First, most social media posts are unlabeled or sparsely annotated, limiting supervised learning. 
Second, posts contain a complex temporal and conversational dynamics, making it difficult to capture transitions in depressive states.
To address these issues, we propose \textbf{CARE}, \textit{a longitudinal \textbf{C}onversational \textbf{A}nalysis with \textbf{R}elational and \textbf{E}vidence-guided graph learning} for context-aware early depression risk detection. 
\textit{CARE} models interactions between posts and responses as Conversational Graphs, employing localized attention to incorporate surrounding messages for context-aware understanding of a user's post. 
Context-enriched post embeddings are organized chronologically to form user-level temporal inter-graph connections, modeling the evolution of mental states across dialogues.
These sequential representations are processed by a time-aware LSTM with adaptive forgetting, an enhanced variant of t-LSTM that dynamically adjusts memory states based on posting intervals.
To handle sparse depressive annotations, \textit{CARE} incorporates an evidence-guided semantic encoder enriching post representations with the Beck Depression Inventory-II (BDI-II) questionnaire and emotional features, then utilizes contextual graph pre-training to extract socially grounded depression signals. We evaluate \textit{CARE} on Reddit posts from the CLEF eRisk 2025 and Moment of Change datasets. Results suggest that \textit{CARE} achieves earlier and more reliable identification of at-risk users compared to state-of-the-art baselines. Beyond depression prediction, \textit{CARE} unveils how unobserved mental states may underpin social media conversations, useful for studying social dynamics in mental health.
}




\maketitle

\section{Introduction}\label{sec1}

Depression represents one of the leading causes of disability worldwide and is projected to become the primary contributor to global disease burden by 2030~\citep{zhang2024change}. Despite its prevalence, depression remains significantly underdiagnosed due to widespread stigma and limited access to mental health screening services. 
This diagnostic gap carries severe consequences: approximately $60\%$ of young people who died from suicide had previously shown signs of depression without receiving a clinical diagnosis~\citep{chaudhary2024youth}. 
\textit{Early depression detection} is therefore critical, yet current screening infrastructure fails to detect individuals at-risk in a timely manner. 

\begin{figure}[!t]
    \centering
    \includegraphics[width=0.95\linewidth]{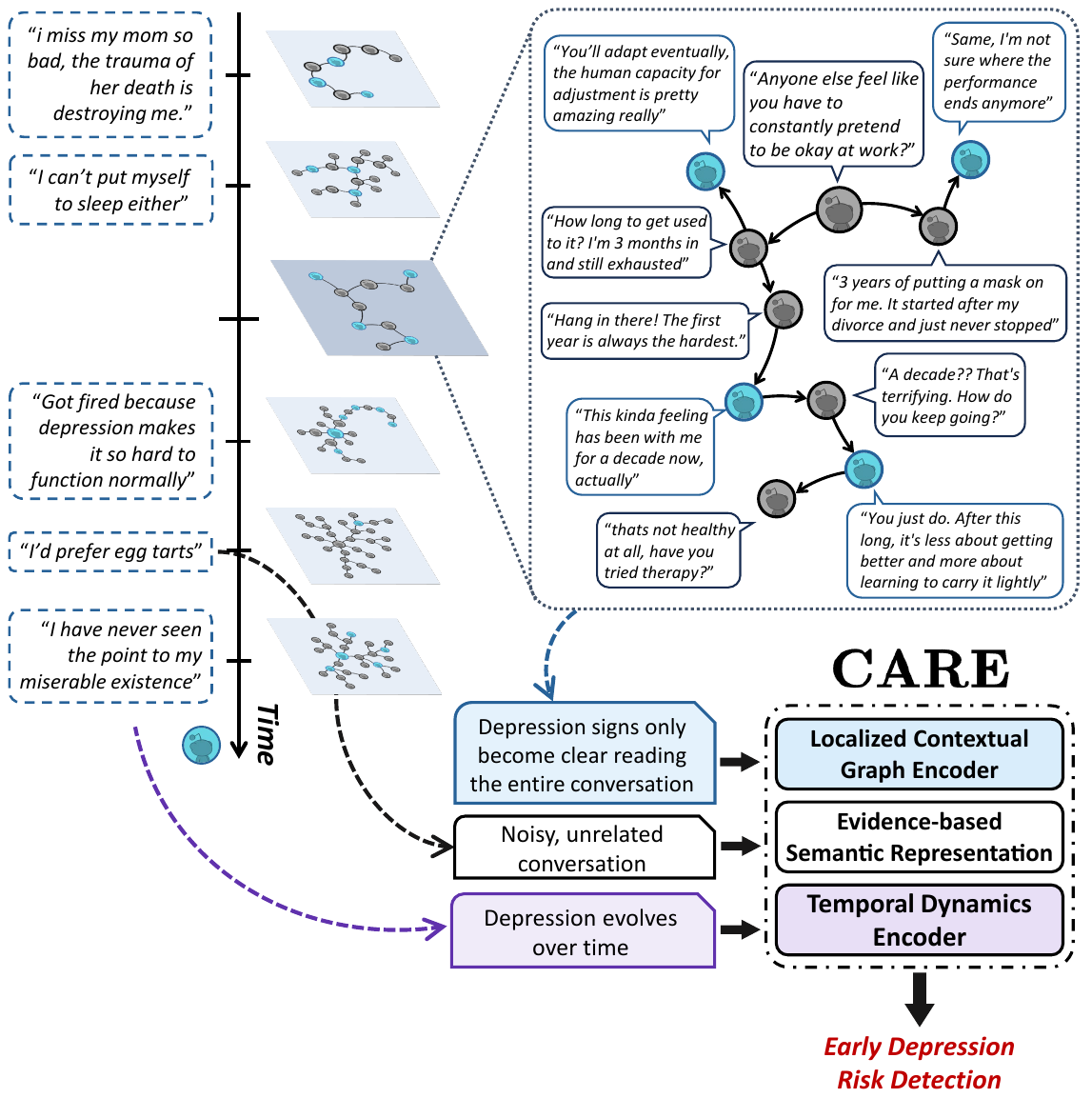}
    \caption{Illustration of the challenges in early depression detection using social media posts and replies as well as our proposed solution.
  \small{\textit{Depression signals emerge gradually through complex conversational interactions, requiring hierarchical contextual reasoning, evidence-informed representation, and temporal modeling to distinguish genuine depressive patterns from isolated mentions across irregular time intervals. The left panel displays a temporal sequence of social media conversations from top to bottom, where blue nodes represent the target user and grey nodes represent other participants in the discussion. The top-right panel zooms into one selected conversation, revealing how depression signals emerge subtly through multi-turn, multi-level exchanges. The bottom-right panel illustrates how \text{CARE} addresses the main challenges posed by the temporal, conversational social context for early depression risk detection (see Fig. \ref{fig:overall_model} for details).}}
   }
   
    \label{fig:intro}
\end{figure}

Social media platforms such as Reddit have become widely accessible, allowing individuals to express their thoughts and emotions freely online. As textual posts are at least partially dictated by one's mental state, those from individuals with depressive tendencies may reveal underlying cognitive fluctuations. Thus, social media data provide a promising, real-time, and non-invasive source for early depression detection.
However, traditional methods~\citep{tadesse2019detection, tejaswini2024depression} rely solely on textual semantics, which makes them ill-suited for social media data, which also contain rich temporal and relational dynamics between users.
As illustrated in Figure~\ref{fig:intro}, depression signals on social media emerge through intricate conversational dynamics, where individual posts may appear ambiguous or non-depressive when examined alone. 
Additionally, potential depressive signals are further obscured by noisy, unrelated discussions spanning multiple topics and evolving irregularly over time, with a user's posting history extending across days, months, or even years. 
Yet, after denoising these posts and contextualizing them within the entire dialogue, one begins to see concerning patterns.

To embrace the opportunities offered by social media data and address the problem of early depression detection, this work aims to perform contextualized early detection of depression. Specifically, we aim to identify users with potential depression as early as possible by analyzing their historical posts and interactions with other users on social media.
Unlike conventional context-agnostic or post-level depression detection methods~\citep{ansari2022ensemble, thekkekara2024attention}, 
our approach enables real-time deployment and allows the model to make more accurate decisions as new user interactions occur, i.e., determining whether sufficient evidence of depression exists or whether continued monitoring is required~\citep{parapar2025overview}. 
Moreover, by considering the full conversational context of each post or reply, we incorporate depressive signals that are socially situated -- signals that may be reinforced, contextualized, or contradicted by peer responses.

\textit{Existing approaches to socially contextualized early detection face several limitations}. 
(i) First, they inadequately model interaction dynamics, often treating context as a monolithic signal~\citep{saad2025contextualized} or conflating messages from the target user with those of others~\citep{larrayoz2025leveraging}. 
(ii) Second, existing temporal methods rely on post-hoc rules or fixed-length decision windows to handle longitudinal data, such as averaging prediction scores over consecutive posts~\citep{saad2025contextualized} or maintaining buffers of high-relevance messages~\citep{zi2025hit}. These rule-based mechanisms are difficult to optimize across diverse user-specific timelines and remain insensitive to irregular time intervals between user interactions, 
leading to fragmented or inconsistent detection outcomes.
(iii)~Third, limited labeled data and class imbalance constrain model training, as user-level labels do not indicate depression onset, necessitating pseudo-labeling strategies that are often simplistic or error-prone.
Available datasets provide only binary user-level labels (depressed or not) without timestamps indicating depression onset, making it unclear when symptoms emerge or subside.
For example, some early posts may precede the onset of depression, while later ones may follow partial recovery, both potentially conflicting with the assigned label.
Existing approaches attempt to address this issue through post-level pseudo-labeling to identify critical depressive messages and augment positive cases, such as relying on percentile-based heuristics for classifying posts as critical or non-critical~\citep{larrayoz2025leveraging}, or selecting the best-performing model on a small positive subset to designate critical depressive signals~\citep{segarra2025elirf}.
However, large-scale automatic identification of critical posts requires high accuracy, as overall model learning quality directly depends on pseudo-label reliability, while these heuristic methods remain simplistic and error-prone.

To address these challenges, we propose \textbf{CARE}, \textit{a longitudinal \textbf{C}onversational \textbf{A}nalysis with \textbf{R}elational and \textbf{E}vidence-guided graph learning} for early depression risk detection. CARE comprises four key components:
graph construction,
semantic-contextual integration,
temporal dynamics encoder,
and evidence-guided decision refinement.

\textit{To overcome the contextual limitation}, our framework represents posts/replies as nodes and the replied relationships between them as edges. By adopting a graph structure, our model preserves the conversational structure and enables the model to capture how interconnected messages within a conversation shape the interpretation of the target user's expressions.
The graph structure enables localized attention mechanisms to distinguish how surrounding messages frame the target user's expressions, i.e., whether they reinforce, neutralize, or reinterpret potential depressive statements. This contextual reasoning helps the model discern whether textual signals indicate potential depressive tendencies or arise from indirect mentions, storytelling, or non-serious discourse. This also recognizes that depression is a socially situated phenomenon whose expressions may be manifested through conversations.
Moreover, conventional end-to-end models trained with a single, final objective often fail to learn these interaction dynamics effectively~\citep{rusch2023survey,lee2023towards}, as Graph Neural Network (GNN) aggregation mechanisms are prone to over-smoothing, which makes node representations indistinguishable, rendering attention weights uniform and uninformative. This prevents the model from maintaining focus on the most relevant contextual information. In CARE, we solve this by introducing a new pre-training strategy for graph learning with a contextual loss: it directly supervises the intermediate representations of the graph encoder and guides the attention mechanism to capture meaningful social dynamics rather than collapsing into redundant or uniform patterns.

\textit{To handle temporal progression adaptively}, we design a Time-sensitive LSTM with an Adaptive Forgetting Mechanism, because standard LSTMs treat time steps as equidistant, failing to model whether a negative signal is a persistent, chronic state or a temporary, isolated event.
This mechanism learns from data how temporal distance should modulate information retention, automatically distinguishing sustained depressive episodes from scattered mentions across long intervals rather than relying on fixed rules.

\textit{Finally, to mitigate the limitation of having few labeled or weakly labeled data}, CARE incorporates specialized training mechanisms.
Our data augmentation strategy first leverages a \texttt{Beck Depression Inventory-II (BDI-II)}~\citep{beck1996beck} symptom-based post-level model to identify high-confidence critical posts, and then creates training samples terminating at these points. This produces more reliable pseudo-labels and better approximates realistic early detection scenarios.

To summarize, this work introduces \textit{CARE}, a \textit{novel longitudinal conversational graph framework} for early depression risk detection.
CARE jointly captures relational dynamics, temporal dependencies, and evidence-guided semantics within hierarchical post–reply threads, enabling interpretable and adaptive modeling of depressive behaviors.
Through comprehensive experiments on the \textit{CLEF eRisk 2025} and \textit{Moment of Change} datasets, CARE achieves state-of-the-art performance in both accuracy and detection timeliness, while offering interpretable insights into how depression-related signals emerge and evolve across social interactions.

\section{Related Work}\label{sec7}
Depression detection from social media texts has attracted increasing attention in recent years,
and a variety of machine learning and deep learning approaches have been developed to enhance detection performance~\citep{tahir2025depression, dalal2024review}.
The problem is typically formulated as binary depression classification task at either user-level or post-level.
Building on binary detection, more advanced problem formulations have emerged, such as severity prediction and early detection from sequential posts.

\paragraph{Depression Detection and Early Identification}
To address the depression detection task, computational approaches have evolved from traditional machine learning to deep learning methods for enhanced textual representation.
Early studies primarily employed traditional machine learning techniques such as Support Vector Machines (SVM)~\citep{hearst1998support}, Logistic Regression, and Random Forest~\citep{breiman2001random},
which relied on hand-crafted features including linguistic patterns and sentiment scores to solve post-level binary classification~\citep{tahir2025depression}.
With the rise of deep learning, neural architectures replaced traditional models by learning richer textual representations.
Early works such as \cite{orabi2018deep} used Word2Vec~\citep{mikolov2013efficient} with Convolutional Neural Networks (CNN)~\citep{lecun1989handwritten} or Bidirectional Long Short-Term Memory (Bi-LSTM)~\citep{zhang2015bidirectional} encoders, later followed by Transformer-based models~\citep{ilias2023calibration} for stronger semantic understanding. Recently, large language models have been explored for both binary and severity detection through prompting or fine-tuning~\citep{xu2024mental, shah2025advancing}.
Despite their effectiveness, these approaches focus solely on textual semantics and do not incorporate complementary signals such as emotional cues.

To overcome the above limitations, recent studies explored enriching inputs beyond textual semantics.
Beyond the standard binary detection task, several works examined depression severity detection, which estimates the intensity of depressive symptoms~\citep{naseem2022early}.
However, severity information extracted from such models has not yet been leveraged as an enrichment feature despite its clinical potential.
In parallel, emotion fusion has gained attention~\citep{zhang2023emotion}.
\cite{turcan2021emotion} combined emotional and stress-related signals for stress detection.
Similarly, \cite{yan2025decen} enriched textual representations by recognizing term-level depressive emotions and modeling their contextual dependencies.
However, these methods mainly enrich text semantics, leaving temporal and social context underexplored.

Another line of research has explored temporal modeling to capture the evolution of users' mental states.
Several studies integrated time intervals into LSTM-based architectures such as T-LSTM and TSE-LSTM to model temporal dependencies in user posts~\citep{naseem2023temporal, sawhney2021phase}.
In addition, \cite{hills2024exciting} introduced a hierarchical Transformer with a Hawkes-inspired~\citep{hawkes1971spectra} temporal layer to model how posting intervals influence users' emotional dynamics.
Despite advances in enriching representations through emotion fusion and temporal dynamics, existing approaches focus on detection accuracy rather than early identification. 

Early detection of depression is crucial for timely intervention and management.
However, to detect depression early, one needs to monitor relevant symptoms and behavior. An effective way to achieve this is to model the temporal dynamics of the disease and, at each time point, make a prediction.
To do so, there are different problem formulations. For example, 
\cite{wu2023exploring} defined early detection within a fixed time window (two weeks prior to self-disclosure), encoding tweets with a BERT-based model distilled from an emotion classifier and predicting user-level depression risk, treating all predictions within the window equally for a single binary output per user.
The CLEF eRisk shared tasks~\citep{losada2017erisk} established a sequential setting where systems predict mental health risks from progressively revealed posts, evaluated by latency-penalized metrics rewarding earlier detection.
Top-performing teams in eRisk competitions have primarily treated this as standard text classification on accumulated posts.
At each new post arrival, \cite{srivastava2022nlp} and \cite{molina2023elirf} aggregate all posts seen so far, extract text features (TF-IDF, Bag-of-words (BOW), Doc2Vec, or Transformer-based embeddings), and apply classifiers (SVM, ensemble methods) to predict mental health status.
\cite{fabregat2024nlp} proposed a retrieval-based alternative: they first re-label posts based on embedding similarity, then, given each new post, they retrieve the most similar posts from the training set and predict based on the majority label.
In parallel, \cite{wang2024esdm} proposed a method that directly targets early detection through delay-based loss functions.
However, these approaches rely solely on a user's posts, without modeling social interactions, as previous eRisk editions lacked conversational context.

The eRisk 2025 edition introduced conversational context to the early detection problem for the first time~\citep{parapar2025overview}.
While it opens new avenues, it also brings new challenges. The testing data now include conversational timelines with posts and replies, enabling systems to model social dynamics alongside individual posting patterns. However, this creates a critical training-testing mismatch: while testing data contain conversational graphs, training data remain in the previous format of individual posts, preventing end-to-end training of graph-based models. Consequently, most participating systems still focus on target users' posts with little or no modeling of conversational context (their detailed methods are described in Section~\ref{sec3.3}).

Despite advances in severity modeling, emotion fusion, and temporal dynamics, integrating these strategies into a unified framework remains challenging.
Moreover, most early detection methods still rely on isolated posts without modeling social interaction, thus motivating graph-based approaches to capture these relational dynamics.

\paragraph{Graph-based Modeling for Depression Detection}
Graph-based modeling has emerged as a powerful approach for mental health detection on social media. Different graph construction strategies have been explored, ranging from semantic-based connections to explicit social interactions.

\textbf{Semantic-based approaches} construct graphs from content without requiring explicit interaction data. \cite{mao2025enhancing} represented posts and words as nodes, with edges weighted by embedding similarity, using Graph Convolutional Networks (GCN)~\citep{kipf2016semi} for post-level depression classification.
\cite{lee2022detecting} built graphs linking post nodes (BERT features) and suicide lexicon word nodes (Word2Vec), with edges connecting posts to the words they contain and co-occurring words, enabling contextual GraphSAGE to propagate semantic signals for suicidality detection. 

\textbf{User-level interaction approaches} model explicit social networks, where nodes represent users and edges encode interactions.
\cite{mihov2022mentalnet} proposed \textit{MentalNet}, which uses a graph with nodes as users and edges resembling interactions to model social context for user-level depression classification. Node's feature is obtained by aggregating the user's sequence of tweets.
However, these approaches aggregate information across entire timelines at coarse user-level granularity. 
To capture temporal evolution, \cite{kuo2023dynamic} segmented user timelines into periods and combined per-period GNN embeddings with Transformers. 

\textbf{Hybrid user-post approaches} integrate both social context and post-level information. 
\cite{sawhney2021suicide} addressed the post-level suicide ideation detection problem by constructing a graph with both user and tweet nodes (linking authors to posts and user interactions), and user nodes' features are aggregated from emotion-based temporal-sequential posts.
Extending this approach, \cite{chen2025heterogeneous} constructed a heterogeneous graph containing users, posts, psychological symbols, and behavioral attributes, using dual-attention and subgraph contrastive learning for depression detection.

\textbf{Fine-grained conversational approaches} focus on modeling interactions at the post-level.
\cite{priyadarshana2025gem} built directed post-level graphs with nodes as posts, edges as replies, same-user links, and temporal proximity connections, then uses a Graph Attention Network for post-level depression detection and severity classification.
Similarly, \cite{singh2024conversationmoc} constructed multiplex graphs where nodes are posts and edges form layers: replies, emotion, or sentiment similarity links. A GCN processes each graph layer, and representations are aggregated for moment of change classification.

Despite these advances, most existing static graph-based methods assume (static) networks with complete graphs are available during training, and existing temporal models operate only on individual posts without incorporating conversational structure. There are, therefore, substantial limitations in current methodological frameworks capable of integrating both temporal and conversational dynamics. In other words, there is not only an academic interest but also a practical need to combine conversational graph modeling with sequential early detection when conversational structure is often unavailable in real-world training data.

\section{Methodology}\label{sec:method}

\subsection{Problem Formulation} \label{sec:problem}
We formalize contextualized early depression detection as a longitudinal sequential decision-making problem. To begin, we establish the notation used throughout this work.

\textbf{Early Depression Detection.} 
We denote by $\mathcal{C}$ the set of all conversational contexts observed for a user over time.
For a given target user, social media interactions are organized chronologically as a sequence of conversations 
$\mathcal{C}_t = \{c_1, c_2, \ldots, c_t\}$, 
where $t$ represents the final time point in the observation period.
Each conversation $c_k$ corresponds to a distinct post--reply thread in which the target user interacts with others across diverse topics. 
At each time point $k \leq t$, the model receives the partial context 
$\mathcal{C}_k = \{c_1, c_2, \ldots, c_k\} \subseteq \mathcal{C}_t$ 
as input to make a depression decision for that moment.

Our objective is to learn a binary decision function 
$f : \mathcal{C} \rightarrow \{0,1\}$ 
that determines whether the target user exhibits signs of depression at a given time point $k$. 
Specifically, given the conversational context $\mathcal{C}_k$ constructed from the user's posts and replies up to time $k$, the model outputs a decision 
$d_k = f(\mathcal{C}_k)$, 
where $d_k = 1$ indicates that the user is likely depressed and $d_k = 0$ denotes otherwise.
This formulation aims to make confident positive diagnoses as early as possible while minimizing false positives due to premature decisions.

\textbf{Conversational Context Structure.} 
In this paper, we define each conversation $c_k$ as a hierarchical structure comprising an initial submission (original post) and its subsequent replies (comments) within a discussion thread. 
This formulation captures both the target user's expressions and the surrounding contextual interactions that shape their meaning.
Throughout this paper, we use the term \textit{conversation} to collectively refer to such post--reply threads, and use \textit{post} to denote both submissions and comments, as they represent equivalent textual units connected through reply relationships.
Formally, each conversation $c_k$ consists of a set of posts 
$c_k = \{p_i\}_{i=1}^{|c_k|}$, 
where $|c_k|$ denotes the total number of posts (nodes) within that conversation.
Each post $p_i$ is further represented as a sequence of sentences 
$p_i = \{s_{i,j}\}_{j=1}^{|p_i|}$, 
where $s_{i,j}$ denotes the $j$-th sentence in $p_i$.

\begin{figure}[!ht]
  \centering
  \rotatebox{90}{
    \begin{minipage}{0.95\textheight}
      \centering
      \includegraphics[width=\textwidth]{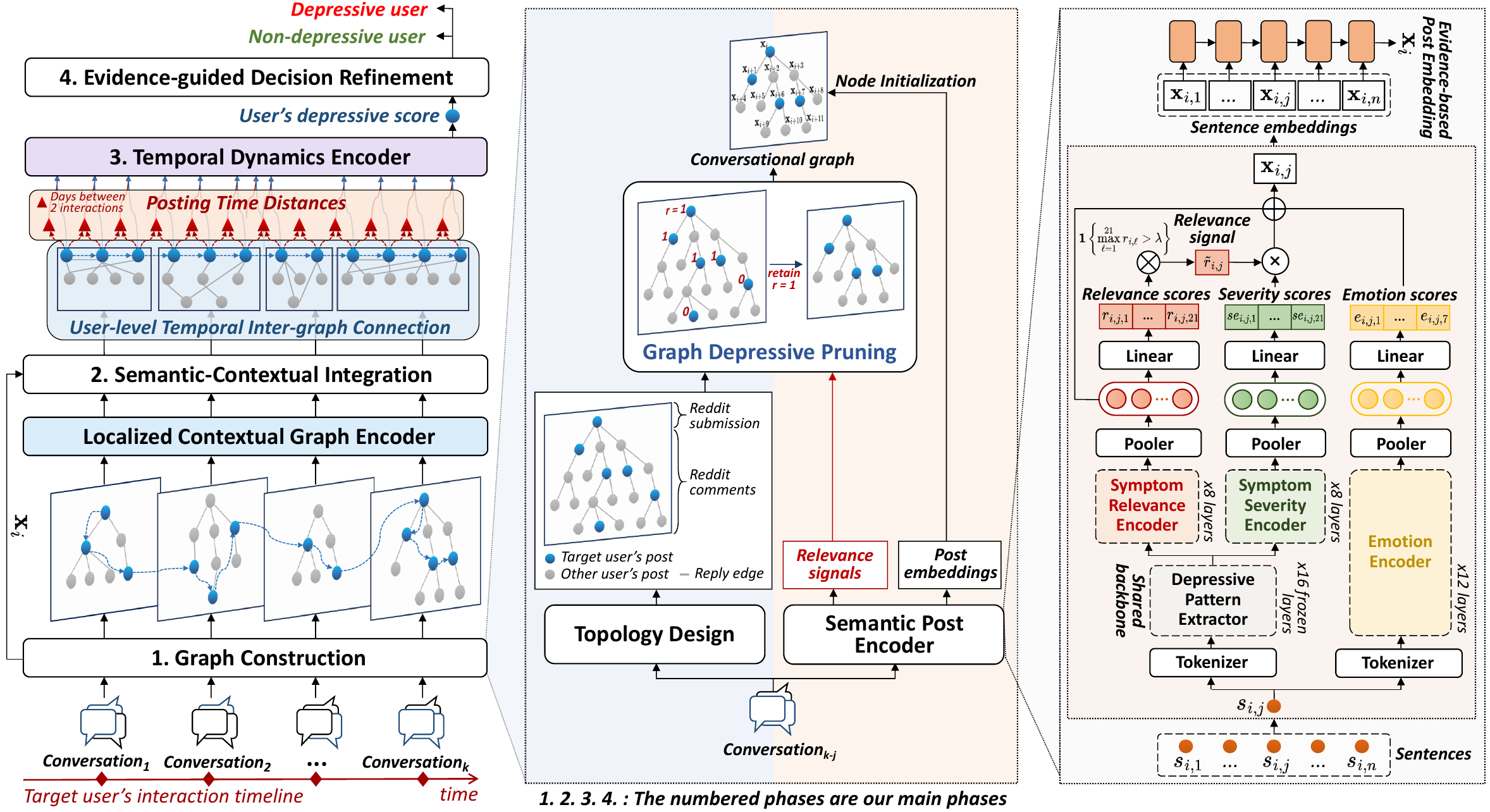}
      \caption{Overview of the proposed CARE model architecture. The main pipeline (left) illustrates the four sequential stages: (1) \textbf{Graph Construction} processes raw conversations into graphs, (2) \textbf{Semantic-Contextual Integration} fuses post semantics with interaction dynamics, (3) \textbf{Temporal Dynamics Encoder} models the longitudinal pattern of the user's potential depression status, and (4) \textbf{Evidence-guided Decision Refinement} makes the final prediction. The middle panel details the \textbf{Graph Construction} stage: it includes topology design, graph pruning, and node initialization using the \textbf{Semantic Post Encoder}. The right panel details the \textbf{Semantic Post Encoder}, a hierarchical model that first generates evidence-based sentence embeddings (bottom right) by fusing \texttt{BDI-II} symptom relevance, severity, and emotion signals, and then aggregates them via an LSTM (top right) to create the final post embedding.}
      \label{fig:overall_model}
    \end{minipage}
  }
\end{figure}

\subsection{Overview of the Proposed Model}
The overall architecture of the proposed \textit{CARE} model is depicted in Figure~\ref{fig:overall_model}.
\textbf{First}, the \emph{Graph Construction} phase (Section~\ref{sec:graph_construction}) builds contextual conversational graphs for each target user's conversations. We initialize node embeddings using our \emph{Semantic Post Encoder} (Section~\ref{sec:post_encoder}), which enriches representations with reliable clinical cues such as \texttt{BDI-II} symptoms and emotional states from the Evidence-based Sentence Encoder. A semantic pruning mechanism (Section~\ref{sec:pruning}) then filters depression-irrelevant nodes, reducing noise and computational cost.
\textbf{Second}, the \emph{Semantic-Contextual Integration} step (Section~\ref{sec:residual}) prepares comprehensive post embeddings by fusing the learned contextual information from the \emph{Localized Contextual Graph Encoder} (Section~\ref{sec:graph}) with the post's independent semantics from the above post encoder.
\textbf{Third}, the \emph{Temporal Dynamics Encoder} (Section~\ref{sec:tlstm}) encodes the target user's refined post embeddings over time, creating a user-level temporal inter-graph connection to capture changes in the user's mental state. This component employs a time-sensitive LSTM with an adaptive forgetting mechanism to effectively model irregular time intervals between posts.
\textbf{Finally}, an \emph{Evidence-guided Decision Refinement} algorithm (Section~\ref{sec:post_processing}) utilizes both the model's aggregated depressive score and explicit symptom indicators from the posts to make a prediction.

Our model is trained via a four-stage progressive pipeline for sentence, post, graph, and user-level encoders (Section~\ref{sec:model_training}).
For explicitly simulating realistic early detection scenarios, the \emph{Temporal Dynamics Encoder} is trained with a depression-aware \emph{data augmentation} strategy that creates training samples terminating at critical pseudo-labeled posts.
We also \emph{pre-train the Contextual Graph Encoder} using a contextual loss on a created dataset specialized for capturing local context, forcing it to learn social dynamics in an embedding space orthogonal to pure semantics, which also mitigates conversational data scarcity.


\subsection{Graph Construction}\label{sec:graph_construction}
This phase constructs the model's input by processing a user's chronological post history into a sequence of interconnected, semantically-enriched conversational graphs. This preparation involves three key steps: defining the graph topology, initializing node embeddings with sentence-level evidence, and pruning irrelevant conversational noise.

\subsubsection{Topology Design}
We model the target user's data as a longitudinal sequence of conversational graphs, with each graph $G_k$ representing a single conversation $c_k$.
\textit{Nodes} in the graph represent posts participating in the conversation. We classify them into two distinct types: posts from the target user and posts from other users.
This distinction differentiates posts potentially related to the target user's mental states and those that are likely due to other users' mental states. This also helps clarify how interactions with others influence the target user. 
\textit{Intra-graph edges} capture the discussion structure between the target user and others.
Specifically, an intra-graph edge connects node $i$ to node $j$ if post $p_i$ replies to post $p_j$ or vice versa.

Naturally, crawled data may contain missing elements, sometimes resulting in branches lacking paths to the original submission post.
We handle such disconnected branches by directly connecting them to the submission post node.
The detailed algorithm can be found in Appendix~\ref{app:algo1}.


\subsubsection{Semantic Post Encoder}\label{sec:post_encoder}
This module initializes a rich vector representation $\mathbf{x}_i$ for each post (node) $p_i$ by hierarchically processing its content.
The module's foundation is the \emph{Evidence-based Sentence Encoder (ESE)}, which first encodes each sentence $s_{i,j}$ of the post $p_i$ into a clinically-informed vector $\mathbf{x}_{i,j}$.
The ESE aims to extract: (1) relevant \texttt{BDI-II} item scores, which respectively measure 21 symptoms of depression and are categorized into cognitive, affective and somatic domains, (2) symptom severity, and (3) emotional states, then fuse these signals to produce the dense, evidence-based sentence embedding $\mathbf{x}_{i,j}$.
Subsequently, an LSTM aggregates this sequence of sentence embeddings in discourse order, capturing the post's overall narrative flow. The final hidden state serves as the comprehensive post embedding $\mathbf{x}_i$: 
\begin{equation}
\mathbf{h}_{i,j}, \mathbf{c}_{i,j} = \text{LSTM}(\mathbf{x}_{i,j}, \mathbf{h}_{i,j-1}, \mathbf{c}_{i,j-1}), \quad
\mathbf{x}_i = \mathbf{h}_{i,|p_i|}
\end{equation}
where $\mathbf{h}_{i,j}$ 
represents the hidden state and $\mathbf{c}_{i,j}$ 
represents the cell state at sentence position $j$ within post $p_i$, and $\mathbf{h}_{i,0}$ and $\mathbf{c}_{i,0}$ are initialized to zero vectors.


\paragraph{Rationale for Hierarchical Encoding}
Direct application of sequence learning mechanisms, such as Transformers
or Long Short-Term Memory (LSTMs)
to entire posts' texts encounter substantial challenges, including high computational cost, processing time, and ineffective information retention for lengthy texts (particularly those discussing topics in depth or sharing personal narratives). 
Our \textit{hierarchical approach of vectorizing smaller sentence-level units} addresses the information loss problem while optimizing computational resources compared to full attention over entire post token sequences. 
Furthermore, existing datasets suitable for direct post-level training provide only depression severity classification or disorder type labels; they lack the comprehensive and reliable depressive symptom-based information available in sentence-level datasets such as CLEF eRisk 2024 Task 1's dataset~\citep{erisk2024overview}. We address this by aggregating a sequence of sentence embeddings, which are provided by the ESE module with clinically-enriched semantic information, thereby producing the informative evidence-based post embeddings while saving computational costs.

\paragraph{Evidence-based Sentence Encoder}\label{sec:sent_encoder}
This module results in the symptom-enriched semantic embedding $\mathbf{x}_{i,j}$ guided by \texttt{BDI-II} depressive symptoms. It aims to capture reliable, clinically informed evidence and integrate it with symptom-based severity levels and emotions.

\textbf{a. Relevance Encoder \& Severity Encoder.}
Based on \texttt{BDI-II} descriptions of 21 depressive symptoms and four severity levels per symptom (increasing levels from 0 to 3, where level 0 indicates \textit{relevance with positive connotation and no depression}, while level 3 indicates \textit{severe symptom manifestation}), the \textit{symptom relevance detection task} determines whether an input sentence discusses the writer themselves and relates to any of the 21 depression symptoms, while the \textit{symptom severity estimation task} determines the severity level for each relevant symptom.
The Symptom Relevance Encoder outputs symptom-informed sentence embedding $\mathbf{v}_{i,j}^r$ and relevance scores $\mathbf{r}_{i,j} = \{r_{i,j,\ell}\}_{\ell=1}^{21} \in [0,1]^{21}$, while the Symptom Severity Encoder outputs severity scores $\mathbf{se}_{i,j} = \{se_{i,j,\ell}\}_{\ell=1}^{21} \in [0,1]^{21}$.

We employ \texttt{DepRoBERTa}~\citep{poswiata2022opi} as the backbone model, which is pre-trained on depression-specific social media data, thus enabling effective transfer of depressive linguistic patterns to fine-grained symptom detection.
To conserve inference resources, the shared Depressive Pattern Extractor comprising the first 16 Transformer layers produces token representations for input sentence $s_{i,j}$:
\begin{equation}
\mathbf{h}_{i,j}^{(16)} = \texttt{DepRoBERTa}^{1-16}(s_{i,j})
\end{equation}




Both the \textit{Symptom Relevance Encoder} and \textit{Symptom Severity Encoder} share the same architectural structure, 
each processing the intermediate hidden states of the backbone model through its last eight fine-tuned Transformer layers and a pooling operation. 
We define a generic symptom encoding function $\Phi_{\tau}(\cdot)$, where $\tau \in \{r, s\}$ denotes the encoder type (\textit{relevance} or \textit{severity}):
\begin{equation}
\begin{gathered}
    \mathbf{h}_{i,j}^{(\tau,24)} =
    \texttt{DepRoBERTa}^{17\!-\!24}_{\tau}(\mathbf{h}_{i,j}^{(16)}) \in \mathbb{R}^{L \times d_{\text{bert}}}, \\
    \mathbf{v}_{i,j}^{(\tau)} = \text{Pooler}_{\tau}(\mathbf{h}_{i,j}^{(\tau,24)}) \in \mathbb{R}^{d_{\text{bert}}},
    \quad
    \mathbf{o}_{i,j}^{(\tau)} = \sigma(\mathbf{v}_{i,j}^{(\tau)} \mathbf{W}_{\tau} + \mathbf{b}_{\tau}) \in [0,1]^{21},
\end{gathered}
\end{equation}
where $\mathbf{W}_{\tau} \in \mathbb{R}^{d_{\text{bert}} \times 21}$ and $\mathbf{b}_{\tau} \in \mathbb{R}^{21}$ are trainable parameters, 
and $\sigma$ denotes the sigmoid activation. 
The outputs of this function correspond to symptom relevance when $\tau = r$ ($\mathbf{o}_{i,j}^{(r)} = \mathbf{r}_{i,j}$) 
and to symptom severity when $\tau = s$ ($\mathbf{o}_{i,j}^{(s)} = \mathbf{se}_{i,j}$).

The relevance branch output determines whether to activate the severity branch through the binary relevance signal $\tilde{r}_i \in \{0,1\}$:
\begin{equation}
\tilde{r}_i = \mathbf{1}\left\{\max_{\ell=1}^{21} r_{i,\ell} > \lambda\right\},\quad
\mathbf{se}'_{i,j} = \bar{r}_i \times \mathbf{se}_{i,j}
\end{equation}
where $\lambda$ is a threshold parameter deciding whether a sentence is related to each symptom or not.
If the sentence relates to no symptoms ($\bar{r}_i = 0$), severity can be immediately set to zero, conserving computational resources.
Moreover, this multi-task learning supports label balance for the severity encoder training.

\textbf{b. Emotion Encoder.}
The Emotion Encoder employs transfer learning from \texttt{RoBERTa-base-emotion}\footnote{Available at \url{https://huggingface.co/bhadresh-savani/roberta-base-emotion}.} for multi-label prediction of seven emotion categories (\textit{Neutral, Surprise, Fear, Sad, Joy, Anger}, and \textit{Love}) for each sentence.
This model provides the user's affective information, which directly relates to users' psychological states.
For input sentence $s_{i,j}$, the encoder outputs $\mathbf{e}_{i,j} \in [0,1]^7$, representing probabilities for each emotion category.

\textbf{The output sentence embedding} $\mathbf{x}_{i,j} \in \mathbb{R}^{d_s}$ integrates information from all three encoders:
\begin{equation}
\mathbf{x}_{i,j} = ([\mathbf{v}_{i,j}^r, (\mathbf{se}'_{i,j} \oplus \mathbf{e}_{i,j}) \mathbf{W}_{\text{fuse}}] \mathbf{W}_{\text{proj}}),
\end{equation}
where $\oplus$ denotes concatenation, $\mathbf{W}_{\text{fuse}} \in \mathbb{R}^{28 \times d_{\text{fuse}}}$ and $\mathbf{W}_{\text{proj}} \in \mathbb{R}^{(d_{\text{bert}} + d_{\text{fuse}}) \times d_{\text{bert}}}$ are projection matrices.
This hierarchical integration preserves symptom-guided semantic information from the relevance encoder while incorporating severity and emotional dimensions through a secondary fusion pathway.

\subsubsection{Graph Depressive Pruning}\label{sec:pruning}

Social media users engage in extensive conversations spanning diverse topics--from technical discussions to entertainment--creating substantial noise for depression detection systems.
Indiscriminately processing all conversational content imposes severe computational costs and dilutes depression signals with irrelevant contextual information.
\textit{To reduce computational cost and filter topical noise}, we prune entire conversations that are irrelevant to depression. A conversational graph is preserved only if the target user posts at least one critical message. A message is deemed critical if it is identified by the ESE as symptom-relevant ($\bar{r}_i = 1$) or contains explicit diagnostic keywords (e.g., ``depression'' and ``diagnosed'').
For preserved graphs, we retain only the critical target post(s) and their immediate conversational context (i.e., direct replies and sibling posts), discarding all other nodes, as shown in the Algorithm~\ref{alg:pruning}.

This phase outputs a chronologically-ordered set of pruned, semantically-enriched conversational graphs, representing the user's filtered interaction history for the downstream encoders.


\begin{algorithm}[h]
\caption{Graph Depressive Pruning}
\label{alg:pruning}
\begin{algorithmic}[1]
\Require Nodes $\mathcal{V}$, Edges $\mathcal{E}$, Target nodes $\mathcal{T} \subset \mathcal{V}$, Relevance signals $\{\bar{r}_i\}_{i \in \mathcal{T}}$, Root node $p_s$, Reply structure: parent mapping $\pi$, children mapping $\chi$
\Ensure Pruned graph $G'=(\mathcal{V}', \mathcal{E}')$
\State Initialize $\mathcal{V}' \leftarrow \{p_s\}$, $\mathcal{E}' \leftarrow \emptyset$
\State \textbf{Step 1: Filter for relevant target nodes}
\State $\mathcal{T}' \leftarrow \{p_i \in \mathcal{T} : \bar{r}_i = 1 \text{ or } (\text{any of ``depression'', ``diagnos''} \in \text{content}(p_i))\}$
\State \textbf{Step 2: Trace paths and add context for relevant targets}
\For{each target node $p_i \in \mathcal{T}'$}
    \State Add $p_i$ to $\mathcal{V}'$
    \State \textbf{Step 2a: Add path from root to target}
    \State Initialize path: $\text{current} \leftarrow p_i$
    \While{$\text{current} \neq p_s$ and $(\text{current}, \pi(\text{current})) \notin \mathcal{E'}$}
        \State $\text{parent} \leftarrow \pi(\text{current}),$
        $\mathcal{E}' \leftarrow \mathcal{E}' \cup \{(\text{current}, \text{parent})\}$, $\mathcal{V}' \leftarrow \mathcal{V}' \cup \{ \text{parent}\}$
        \State $\text{current} \leftarrow \text{parent}$
    \EndWhile
    \State \textbf{Step 2b: Add sibling nodes (if target is not root)}
    \If{$p_i \neq p_s$}
        \State $\text{parent} \leftarrow \pi(p_i)$
        \For{each sibling $s \in \chi(\text{parent})$ where $s \neq p_i$}
            \If{$\text{content}(s) \neq \emptyset \text{ and } \text{content}(s) \neq \text{``[removed]''} \text{ and } (s, \text{parent}) \notin \mathcal{E'}$}
                \State $\mathcal{E}' \leftarrow \mathcal{E}' \cup \{ (s, \text{parent})\}$, $\mathcal{V}' \leftarrow \mathcal{V}' \cup \{ s\}$
            \EndIf
        \EndFor
    \EndIf
    \State \textbf{Step 2c: Add child nodes}
    \For{each child $c \in \chi(p_i)$}
        \If{$\text{content}(c) \neq \emptyset \text{ and } \text{content}(c) \neq \text{``[removed]''} \text{ and } (c, p_i) \notin \mathcal{E'}$}
             \State $\mathcal{E}' \leftarrow \mathcal{E}' \cup \{ (c, p_i)\}$, $\mathcal{V}' \leftarrow \mathcal{V}' \cup \{ c\}$
        \EndIf
    \EndFor
\EndFor
\State \Return $\mathcal{V}'$, $\mathcal{E}'$
\end{algorithmic}
\end{algorithm}

\subsection{Semantic-Contextual Integration}\label{sec:residual}
This phase refines the initial, evidence-based post embedding $\mathbf{x}_i$ (Section~\ref{sec:post_encoder}) by integrating its surrounding social context.
We propose the \textit{Localized Contextual Graph Encoder} to capture interactions between users and the influence other users have on the target posts. We also propose \textit{Semantic-Contextual Integration} to coherently merge original target post information with contextual information. Together, they enable our model to clearly distinguish the target user's potential mental states from the influence of other users.

\subsubsection{Localized Contextual Graph Encoder}\label{sec:graph}

Assessing a user's depression risk based solely on the textual content of an individual post is inherently limited, as depressive signals are often embedded within broader conversational dynamics.
Posts may refer to others' mental health conditions, revisit earlier discussions, or respond to supporting or challenging comments.
Consequently, effective modeling requires representing each target post in relation to its surrounding interactions within the discussion thread.
\textit{Existing methods} for contextualized early depression detection often summarize entire conversations or concatenate comments to derive contextual embeddings. However, such approaches fail to model how specific user-to-user exchanges shape the interpretation of a target post.

We therefore propose the \textit{Localized Contextual Graph Encoder} using Graph Attention Networks (GAT)~\citep{velickovic2017graph} to learn fine-grained dependencies between the target node and its immediate neighbors.
This localized attention mechanism allows the model to distinguish whether surrounding messages amplify, question, or neutralize depressive expressions--an essential capability for differentiating between genuine self-disclosure and external discussion about others' mental states.
%
%
For a target node $p_i$ with embedding $\mathbf{x}_i \in \mathbb{R}^{d_{\text{bert}}}$ and its neighbors $p_j \in \mathcal{N}(i)$, the attention coefficients and contextual embedding are computed as:
\begin{equation}
\mathbf{x}'_i = 
\sigma\!\left(
\sum_{j \in \mathcal{N}(i)} 
\frac{
\exp\!\big(\text{LeakyReLU}(\mathbf{a}^\top [\mathbf{x}_i\mathbf{W} \oplus \mathbf{x}_j\mathbf{W}])\big)
}{
\sum_{k \in \mathcal{N}(i)} 
\exp\!\big(\text{LeakyReLU}(\mathbf{a}^\top [\mathbf{x}_i\mathbf{W} \oplus \mathbf{x}_k\mathbf{W}])\big)
}
\, \mathbf{x}_j\mathbf{W}
\right),
\end{equation}
where $\mathbf{W} \in \mathbb{R}^{d_{\text{bert}} \times d_{\text{bert}}}$ is a learnable weight matrix, 
$\mathbf{a} \in \mathbb{R}^{2d_{\text{bert}}}$ is a learnable attention vector, 
and $\sigma$ denotes the ELU activation function.


\subsubsection{Strategies for Integrating Semantic and Contextual Information}
Contextual information becomes saturated with surrounding user information and general conversation topics, yet our detection of the target user's depression level largely depends on what that user wrote.
Cases exist where target users comment topic-inappropriately or merely console others, while the actual depressed individuals are the surrounding users in the network.
In these cases, where information conflicts between target user posts and surrounding posts, relying solely on contextual embeddings would produce errors.
We therefore propose the \textit{Semantic-Contextual Integration} mechanism to leverage and clearly distinguish features carrying original post information from features carrying contextual information.
The final post embedding for post $p_i$ is aggregated as:
\begin{equation}
\hat{\mathbf{x}}_i = (\mathbf{x}_i \oplus \mathbf{x}'_i) \mathbf{W}_{\text{sci}} + \mathbf{b}_{\text{sci}},
\end{equation}
where $\oplus$ denotes concatenation, $\mathbf{W}_{\text{sci}} \in \mathbb{R}^{2d_{\text{bert}} \times d_{\text{bert}}}$ is a learnable weight matrix, and $\mathbf{b}_{\text{sci}} \in \mathbb{R}^{d_{\text{bert}}}$ is a learnable bias parameter.
This formula results in a combined representation that preserves both the target user's semantic information and the contextual signals from other users in the network.

\subsection{Temporal Dynamics Encoder}\label{sec:tlstm}
One cannot determine that an individual has depression solely based on one's predicted, potentially transient mental status at time point $k$; rather, it requires temporal tracking for reliable depression signals, such as intense mood or sustained poor mood over a specific time period.
To perform the latter, we propose the \textit{Temporal Dynamics Encoder} to track the longitudinal progression of a user's mental state.

\subsubsection{User-level Temporal Inter-graph Connection}
We establish a \textit{User-level Temporal Inter-graph Connection} by chronologically ordering all posts belonging only to the target user. 
Crucially, the nodes in this sequence are not the initial post representations, but the final, socially-contextualized embeddings $\hat{\mathbf{x}}_i$ from the Semantic-Contextual Integration phase (Section~\ref{sec:residual}). 
This ensures that the sequence to be modeled represents a series of socially-contextualized moments.
The result is the definitive input sequence for the encoder, $\langle \hat{\mathbf{x}}_1, \hat{\mathbf{x}}_2, \dots, \hat{\mathbf{x}}_{\text{n}(k)} \rangle$, where $\text{n}(k) = \sum_{j=1}^{k} |c_j|$ presents the total number of the target user's posts up to time $k$.

\subsubsection{Time-sensitive LSTM with Adaptive Forgetting Mechanism}
When modeling longitudinal social media data, one of the primary challenges is that the \textit{time gaps} $\Delta_t$ between posts are highly irregular, spanning from minutes to months. Standard recurrent networks, such as LSTMs, which treat time steps as equidistant, fail to model whether a negative signal is a persistent, chronic state or a temporary, isolated event.

To address this, we design a \emph{Time-sensitive LSTM with an Adaptive Forgetting Mechanism}.
Unlike traditional Time-aware LSTMs~\citep{baytas2017patient} that use a fixed-decay function, our model learns the temporal decay $g(\Delta_t)$ as a trainable function of the time gap $\Delta_t$.
This adaptive modeling is critical for early depression detection: as inference occurs sequentially at each timestep, the model automatically focuses on relevant signals, determining it as a chronic depressive episode or temporary/scattered negative posts. This data-driven approach replaces rigid, manually-designed rules (e.g., fixed evidence windows or predetermined decay rates) that fail to generalize across diverse user behaviors and depression manifestations, allowing the model to learn optimal forgetting patterns from the data.


Mechanically, the model first computes the standard LSTM gates ($\mathbf{i}_t, \mathbf{f}_t, \mathbf{o}_t, \tilde{\mathbf{C}}_t$).
Its novelty lies in the update of the cell state $\mathbf{C}_t$. Instead of using $\mathbf{C}_{t-1}$ directly, it decomposes the previous memory into a long-term component $\mathbf{C}_{t-1}^L$ and a short-term component $\mathbf{C}_{t-1}^S$. This short-term memory is then explicitly discounted by the learned, time-gap-dependent decay $g(\Delta_t)$. The adjusted memory $\mathbf{C}_{t-1}^*$ is then used for the final update. The key equations for this adaptive memory update are:
\begin{align*}
    \mathbf{C}_{t-1}^S &= \tanh(\mathbf{C}_{t-1} \mathbf{W}_d + \mathbf{b}_d), \\
    \mathbf{C}_{t-1}^L &= \mathbf{C}_{t-1} - \mathbf{C}_{t-1}^S, \\
    g(\Delta_{t}) &= \sigma(\Delta_{t} \mathbf{W}_\delta + \mathbf{b}_\delta), \\
    \mathbf{C}_{t-1}^* &= \mathbf{C}_{t-1}^L + (g(\Delta_{t}) \odot \mathbf{C}_{t-1}^S), \\
    \mathbf{C}_t &= \mathbf{f}_t \odot \mathbf{C}_{t-1}^* + \mathbf{i}_t \odot \tilde{\mathbf{C}}_t, \\
    \mathbf{h}_t &= \mathbf{o}_t \odot \tanh(\mathbf{C}_t),
\end{align*}
where $\mathbf{W}_d \in \mathbb{R}^{d_{\text{bert}} \times d_{\text{bert}}}, \mathbf{b}_d \in \mathbb{R}^{d_{\text{bert}}}, \mathbf{W}_\delta \in \mathbb{R}^{1\times 1}, \text{and } \mathbf{b}_\delta \in \mathbb{R}$ are learnable parameters. This mechanism allows the network to automatically determine how much of the short-term state to forget based on the elapsed time $\Delta_t$, enabling more robust and adaptive longitudinal modeling.

\paragraph{Advantages of Making Real-time Inference}
Leveraging LSTM's strength of computing subsequent states based solely on previous state outputs, when the target user has a new interaction, we need not re-encode and re-infer the entire target post sequence from history.
Instead, to infer the model at time point $k$, we only need to save the state from time point $k-1$, encode the conversation at time point $k$, learn on the graph at time point $k$, and compute time distance $\Delta_{k}$ to obtain the new score.
This approach conserves substantial time and computational resources, making it suitable for real-time applications:

\begin{equation}
\begin{aligned}
\mathbf{h}_k, \mathbf{C}_k &= f_{\text{T-LSTM}}(\hat{\mathbf{x}}_k, \mathbf{h}_{k-1}, \mathbf{C}_{k-1}, \Delta_{k}), \\
score_k &= \sigma(\mathbf{h}_k \mathbf{W}_{\text{out}} + b_{\text{out}}) \in [0,1],
\end{aligned}
\end{equation}
where $f_{\text{T-LSTM}}$ denotes the Time-sensitive LSTM function as defined above, $\mathbf{W}_{\text{out}} \in \mathbb{R}^{d_h \times 1}$ and $b_{\text{out}} \in \mathbb{R}$ are learnable parameters that project the hidden state to a depression probability score, and $score_k \in [0,1]$ represents the depression score at time $k$.

\subsection{Evidence-guided Decision Refinement}\label{sec:post_processing}
To make more accurate and earlier decisions, we propose an \emph{Evidence-guided Decision Refinement} mechanism that fuses the model's aggregated depression score with explicit textual evidence. 
Rather than relying on a single threshold, this strategy follows a hierarchical decision logic. 
Let $s_k$ denote the model's predicted depression score for the target user at time $k$, and let $\bar{r}_{i,j}$ represent the relevance confidence of sentence $t_{i,j}$ within post $p_i$. 
We define the indicator 
$\delta_{\text{both}}(t_{i,j}) = 1$ 
if the content of $t_{i,j}$ contains both the keywords ``depression'' and ``diagnos'' (the stemmed form of ``diagnosis'' capturing its morphological variants), and $0$ otherwise. 
Then, the final decision $d_k \in \{0,1\}$ is given by
\begin{equation}
d_k =
\begin{cases}
1, & \text{if } \max_{i,j}(\bar{r}_{i,j} \, \delta_{\text{both}}(t_{i,j})) = 1,\\[4pt]
1, & \text{if } \max_{i,j}((1-\bar{r}_{i,j}) \, \delta_{\text{both}}(t_{i,j})) = 1 \text{ and } s_k > 0.45,\\[4pt]
1, & \text{if } s_k > 0.5,\\[4pt]
0, & \text{otherwise.}
\end{cases}
\label{eq:evidence_refinement}
\end{equation}
This evidence-guided refinement enables substantially earlier detection when explicit or implicit self-disclosures of depression diagnosis appear, 
while maintaining robustness in cases lacking textual evidence by reverting to the model's intrinsic confidence.

\subsection{Model Training and Optimization}\label{sec:model_training}

Our model's training is a sequential four-stage pipeline, meticulously designed to progressively build and refine knowledge, from foundational clinical semantics at the sentence level to complex temporal and social dynamics at the user level.
Each stage's output serves as the input for the next, ensuring a robust and specialized architecture:
\begin{itemize}
    \item \textbf{Stage 1: Evidence-based Sentence Encoder (ESE) Training.} 
    This stage employs a multi-task framework for the Relevance-Severity Encoders, stabilized by \textit{Curriculum Learning}, to separately optimize for symptom relevance (classification) and severity (regression) and handle imbalanced data.
    To enhance the challenging severity estimation task, we introduce a novel \textit{Adaptive Regression Contrastive Learning} loss specialized for the regression problems, which improves convergence and representation quality by enforcing feature similarity based on reference score proximity.
    This technique is stabilized by an \textit{adaptive loss weight} that dynamically balances the MSE and contrastive objectives to ensure stable and rapid training.
    Concurrently, an \textit{Emotion Encoder} is fine-tuned on a large-scale emotion dataset to capture affective signals.

    \item \textbf{Stage 2: Semantic Post Encoder Training.} 
    This stage transfers sentence-level knowledge to the post level, creating an encoder optimized for two goals: (1) knowledge transfer to other modules in the main model, and (2) generating reliable pseudo-labels for the next pre-training stage.
    It is trained on post-level datasets using a combined \textit{BCE and MSE loss} to capture both binary depression classification and fine-grained severity distinctions.

    \item \textbf{Stage 3: Contextual Graph Encoder Pre-training.} 
    To solve the problem of the graph module being unsupervised in traditional end-to-end training and conversational data scarcity, we introduce a dedicated pre-training stage.
    The module is trained on a custom-built, pseudo-labeled \textit{conversational} dataset with a contextual loss.
    This crucial step forces the graph encoder to learn representations of social dynamics (e.g., reinforcement, support) in an \textit{orthogonal embedding space}, complementary to the semantic features.

    \item \textbf{Stage 4: Temporal Dynamics Encoder Training.} 
    The final, complete model is trained on the user-level eRisk dataset. To address the challenge of weak labels (no depression onset timestamps), we propose a depression-aware \textit{data augmentation} strategy.
    This technique generates multiple, shorter training samples per positive user, each terminating at a ``critical depressive post'', thereby simulating realistic early detection scenarios and mitigating class imbalance.
\end{itemize}
Full technical details, dataset specifications, and loss formulations are provided in Appendix~\ref{app:training_details}.

\subsubsection{Pre-training Strategy for Contextual Graph Encoder} \label{sec:gat_pretrain}
A significant challenge for early depression prediction on conversational data is that available datasets, like eRisk, provide only user-level labels and lack conversational data, offering only a chronological sequence of the target user's posts.
Conventional end-to-end training on such data, using a single loss function at the final output, leaves the internal graph learning module completely unsupervised. Without explicit guidance, the graph module may aggregate contextual information arbitrarily, potentially learning meaningless patterns or, worse, representations that merely duplicate the semantic features from the post encoder rather than capturing genuine conversational dynamics.

To address this, we propose a \textit{Contextual Graph Encoder Pre-training Strategy} with a contextual loss.
This approach introduces task-specific supervision by pre-training the graph module on a \textit{pseudo-labeled conversational dataset}. This dedicated supervision forces the graph module to learn representations of social interaction (e.g., support and reinforcement) in a \textit{complementary, orthogonal embedding space}--one that is distinct from the semantic (symptom-based) space learned by the post encoder. This ensures that the final \textit{Semantic-Contextual Integration} (Section~\ref{sec:residual}) fuses two different and complementary sources of information.

\textbf{Training Procedure.} We created this auxiliary dataset by crawling the full conversational histories of 87 users (48 positive, 39 control), identified by manually verifying explicit self-diagnosis statements in depression-related subreddits.
This dataset, however, is too small (2,195 conversations) to train the full model without significant overfitting.
Therefore, we use it only to pre-train the graph module with our contextual loss.
After pre-training, this context-aware graph module is \textbf{frozen}, while the trainable Post Encoder and Temporal Dynamics Encoder modules self-adjust to leverage both the semantic and contextual embedding spaces, allowing the model to train on the large-scale, non-conversational eRisk dataset.
This two-stage approach allows the model to learn fundamental social dynamics from the small conversational dataset while still achieving broad generalization from the large user-level dataset.
The dataset creation process and the formulation of training loss are detailed in Appendix~\ref{app:training_details}.

\subsubsection{Data Augmentation for User-level Early Depression Detection}
Training data contains only user-level labels without annotations for depression onset timing, while the user's state at depression onset may differ from their current state during the labeled period, making direct training on the entire user timeline suboptimal.
We therefore propose a \textit{data augmentation} solution to facilitate early detection by creating new positive data samples that terminate earlier at the suspected depression onsets, thereby also balancing the disparity between positive and negative labels.

To better simulate real-time early detection, we augment positive users by creating multiple, shorter training samples.
Using a sliding window of size $W$, we generate training instances that terminate at ``critical depressive posts'' (score $> 0.5$), as identified by our post encoder. This process, formalized in Algorithm~\ref{alg:augmentation}, uses controlled overlap to create diverse, plausible detection scenarios from a single user. If no critical posts are found, a single sample of the first $W$ conversations is conservatively used.

\begin{algorithm}[h]
\caption{Data Augmentation for Early Detection}
\label{alg:augmentation}
\begin{algorithmic}[1]
\Require User posts timeline $\{p_1, \ldots, p_n\}$, Depression scores $\{s_{\text{depress}_1}, \ldots, s_{\text{depress}_n}\}$, User label $y_{\text{user}} \in \{0,1\}$, Window size $W$, Overlap percentage $\rho \in [0,1)$
\Ensure Augmented training samples
\If{$y_{\text{user}} = 1$}
    \State $w \leftarrow \min(W, n)$
    \State $\text{step} \leftarrow \lfloor w \cdot (1 - \rho) \rfloor$  \Comment{Non-overlapping portion}
    \State $\text{created} \leftarrow \text{False}$
    \State $i \leftarrow w - 1$  \Comment{Start from window end}
    \While{$i < n$}
        \If{$s_{\text{depress}_i} > 0.5$}  \Comment{Critical depressive post detected}
            \State $\text{start} \leftarrow \max(0, i - w + 1)$
            \State Create augmented sample: $\{p_{\text{start}}, \ldots, p_i\}$ with label 1
            \State $\text{created} \leftarrow \text{True}$
            \State $i \leftarrow i + \text{step}$  \Comment{Slide window by step size}
        \Else
            \State $i \leftarrow i + 1$  \Comment{Continue searching}
        \EndIf
    \EndWhile
    \If{NOT created}  \Comment{No critical posts found}
        \State Create augmented sample: $\{p_1, \ldots, p_w\}$ with label 1
    \EndIf
\Else
    \State Use original timeline $\{p_1, \ldots, p_n\}$ without augmentation
\EndIf
\end{algorithmic}
\end{algorithm}

\section{Experimental Results}\label{sec3}
In this section, we present our experimental study, covering both the setup and results. We first describe the datasets, evaluation metrics, baseline models, and hyperparameter configurations used in the experiments. 
We then report the overall performance of \textit{CARE} compared with state-of-the-art (SOTA) baselines, followed by detailed analyses of model components and hyperparameters.
\subsection{Experimental Setup}
\subsubsection{Datasets}
We evaluate the proposed \textit{CARE} model on the CLEF eRisk 2025 Task 2 benchmark dataset~\citep{parapar2025overview}, which focuses on contextualized early detection of depression. 
Unlike previous eRisk editions that provided chronological sequences of isolated user posts, this benchmark incorporates full conversational contexts from Reddit discussion threads.
For each target user, the dataset includes not only their own messages but also all contributions from other participants in the thread, along with the interaction structure linking these messages (e.g., replies and comment chains). 
The dataset categorizes users into two groups: depressed and control (non-depressed).

The training and testing sets exhibit significant distributional differences. The training set is derived from eRisk 2017, 2018, and 2022 evaluation data~\citep{losada2017erisk, losada2018overview, parapar2022overview}, containing only sequential posts from target users without conversational context, and 10\% of the training data is reserved for validation. In contrast, the testing set from eRisk 2025 provides complete conversational threads with full dialogue structures and multi-participant interactions.
Table~\ref{tab:dataset-table} presents detailed statistics of the dataset.

\begin{table}[t]
\centering
\caption{An overview of the training and testing datasets.}
\label{tab:dataset-table}
\begin{tabular}{lcccc}
\toprule
\multirow{2}{*}{\textbf{Metric}} 
  & \multicolumn{2}{c}{\textbf{Training set}} 
  & \multicolumn{2}{c}{\textbf{Testing set}} \\
\cmidrule(lr){2-3} \cmidrule(lr){4-5}
  & \textbf{Depressed} & \textbf{Otherwise} 
  & \textbf{Depressed} & \textbf{Otherwise} \\
\midrule
\textit{Number of subjects} & 312 & 2{,}795 & 102 & 807 \\
\textit{Avg. duration (days)} & $\approx650.3$ & $\approx662.6$ & $\approx1,695$ & $\approx958$ \\
\textit{Submissions (posts \& comments)} \\
\quad Number of submissions & 125{,}554 & 1{,}673{,}588 & -- & -- \\
\quad Avg. submissions per subject & 402.4 & 598.8 & -- & -- \\
\quad Avg. words per submission & 27.5 & 23.1 & -- & -- \\[2pt]
\textit{Threads (conversations)} \\
\quad Number of threads & -- & -- & 40{,}563 & 238{,}033 \\
\quad Avg. threads per subject & -- & -- & 397.7 & 295.9 \\
\quad Avg. comments per thread & -- & -- & 65.1 & 44.6 \\
\quad Avg. words per comment & -- & -- & 33.8 & 25.6 \\
\bottomrule
\multicolumn{5}{r}{\footnotesize \textit{–-: indicates not applicable.}}
\end{tabular}
\end{table}

\subsubsection{Evaluation Metrics}
We adopt the official evaluation metrics from the eRisk 2025 Task 2 benchmark to assess both detection accuracy and timeliness of early intervention.

\paragraph{Classification Metrics}


We employ standard binary classification metrics, including \texttt{Precision}, \texttt{Recall}, and \texttt{F1}-score to evaluate detection accuracy with respect to the positive class (depression). These metrics assess classification performance without considering the longitudinal aspect of early detection.

\paragraph{Early Risk Metrics}
The temporal dimension of early risk detection is captured through two complementary metrics: 
(1) Early Risk Detection Error (\texttt{ERDE})~\citep{losada2016test} incorporates a penalty for delayed correct alerts using a sigmoid-based cost function, though it suffers from rapid penalty saturation and limited interpretability.
(2) Latency-weighted F1-score ($F_{latency}$) addresses \texttt{ERDE}'s limitations by combining detection effectiveness with temporal efficiency. 
The latency of true positive detections is measured as:
\begin{equation}
    \texttt{latency}_{TP} = \text{median}\{k_u : u \in U, d_u = g_u = 1\},
\end{equation}

\noindent where $k_u$ is the number of posts processed before issuing an alert for user $u$, $d_u$ is the system decision, and $g_u$ is the ground truth label. Each true positive decision is assigned a delay penalty:

\begin{equation}
    \texttt{penalty}(k_u) = -1 + \frac{2}{1 + e^{-p \cdot (k_u - 1)}},
\end{equation}

\noindent where parameter $p$ controls the penalty growth rate~\footnote{Following the eRisk 2025 benchmark, we set $p = 0.0078$.}. The overall speed factor is:

\begin{equation}
    \text{speed} = 1 - \text{median}\{\text{penalty}(k_u) : u \in U, d_u = g_u = 1\}
\end{equation}

\noindent Finally, $F_{latency}$ combines accuracy and speed:

\begin{equation}
    F_{latency} = F_1 \times \text{speed}.
\end{equation}

\noindent This metric ranges from 0 to 1, where 1 represents perfect first-post detection. Crucially, $F_{latency}$ overcomes \texttt{ERDE}'s limitations by providing: (i) smooth penalty growth that better differentiates detection delays; (ii) a perfect score of 1.0 for first-post detection; (iii) equal weighting across all users regardless of their posting patterns; and (iv) intuitive interpretation where the score directly reflects the trade-off between accuracy and timeliness. Given these substantial advantages, \textbf{$F_{latency}$ serves as the primary evaluation metric} as it most accurately captures the dual objectives critical for real-world early detection. F1-score and \texttt{ERDE} are reported as secondary metrics for baseline comparison.

\subsubsection{Method Comparison}\label{sec3.3}
To evaluate the effectiveness of our \textit{CARE} model, we compare it against the best-performing configurations (highest $F_{latency}$) from the top-ranked systems in the CLEF eRisk 2025 task 2 on early depression detection.

\textbf{UET}~\citep{mai2025uet} serves as our baseline and represents a simplified version of \textit{CARE}. It includes only the \textit{Evidence-based Sentence Encoder} (without the \textit{Emotion Encoder}) to filter depression-relevant sentences from posts. The filtered sentences and their severity scores are aggregated across posts and processed by parallel BiLSTMs to generate user-level scores. Compared to \textit{CARE}, instead of using graph-based conversational modeling, the baseline employs handcrafted rules to leverage conversational context.

\textbf{HIT-SCIR}~\citep{zi2025hit} used LLMs to generate synthetic comments and summaries, addressing training-inference data mismatch. They fine-tuned transformers on augmented data, filtered posts using \texttt{BDI-II} symptom similarity, buffered relevant posts, and triggered alerts when consecutive posts exceeded thresholds.

\textbf{ELiRF-UPV}~\citep{casamayor2025elirf} fine-tuned a Transformer-based model with augmented training data. Their augmentation identified the first depression-indicative post, then relabeled preceding segments as negative and following segments as positive to teach models depression progression patterns.

\textbf{HU}~\citep{saad2025contextualized} addressed train-test domain mismatch by using LLMs to summarize concatenated posts while preserving emotional cues, then fine-tuned BERT for classification. Alerts were triggered when sliding window averages of consecutive predictions exceeded thresholds.


\textbf{PJs-team}~\citep{vachharajani2025transformer} filtered posts by measuring similarity to \texttt{BDI-II} symptoms using sentence transformers, then prompted multiple LLMs to classify filtered content, combining predictions via majority voting.



\subsection{Results and Analysis}
\begin{table}[t]
\centering
\setlength{\tabcolsep}{5pt}
\caption{Model comparison between the proposed \textit{CARE} model and competitors on eRisk 2025 Task 2 (\%).}
\label{tab:overall-result}
\begin{tabular}{@{}lccccccccc@{}}
\toprule
\textbf{Team}                         & \textbf{P} & \textbf{R} & \textbf{F1}  & $\boldsymbol{\textbf{ERDE}_5}$ & $\boldsymbol{\textbf{ERDE}_{50}}$ & $\boldsymbol{\textbf{L}_{TP}}$ & \textbf{speed} & $\boldsymbol{\textbf{F}_{latency}}$
\\ \midrule
HIT-SCIR                      & 77.00      & \underline{94.00} & \underline{85.00} & 09.00 & \underline{3.00} & 8  & 97.00      & \underline{82.00} \\
ELiRF-UPV                     & \underline{78.00}      & 81.00      & 79.00  & \underline{08.00}      & 4.00      & 7  & \underline{98.00} & 78.00 \\
HU                            & 72.00      & 77.00      & 75.00  & 10.00      & 5.00      & 11 & 96.00      & 72.00 \\
PJs-team                      & 66.00      & 75.00      & 71.00  & 09.00      & 6.00      & 17 & 94.00      & 66.00 \\
UET (our baseline)            & 63.00      & 86.00      & 73.00  & 09.00      & 4.00      & 16 & 94.00      & 68.00 \\
\midrule
\textbf{CARE} (our model) & \textbf{80.16} & \textbf{99.02} & \textbf{88.60} & \textbf{6.20} & \textbf{2.12} & \textbf{5} & \textbf{98.44} & \textbf{87.21} \\
\bottomrule
\multicolumn{9}{r}{\footnotesize P: Precision, R: Recall, F1: F1-score, L$_{TP}$: Latency$_{TP}$} \\
\multicolumn{9}{r}{\footnotesize Latency$_{TP}$: median posts for true positive decision} \\
\multicolumn{9}{r}{\footnotesize \textit{Best scores in \textbf{bold}, second best \underline{underlined}}}
\end{tabular}
\end{table}

Table~\ref{tab:overall-result} presents a comprehensive comparison of our proposed \textit{CARE} method against the top-performing teams from the eRisk 2025 across standard classification metrics and early risk detection measures.
\textit{CARE} achieves superior performance across nearly all evaluation metrics. For standard classification, our method attains the highest Precision (80.16\%), Recall (99.02\%), and F1-score (88.60\%), representing a 3.60\% improvement over the previous best F1-score by HIT-SCIR. The exceptionally high Recall demonstrates strong capability in identifying depression cases while maintaining robust Precision, effectively minimizing both false negatives and false positives.

For early risk detection metrics, \textit{CARE} demonstrates exceptional performance across all temporal measures. Our method achieves the lowest $\texttt{ERDE}_{5}$ and $\texttt{ERDE}_{50}$ scores of 6.20\% and 2.12\%, significantly outperforming all competing methods. More importantly, \textit{CARE} achieves the lowest latency$_{TP}$ of 5 conversations, the highest speed of 98.44\%, and best $F_{latency}$ of 87.21\%, indicating superior ability to detect depression cases early while maintaining high accuracy. The latency of 5 represents a substantial improvement over our baseline and all competing methods.

Compared to our baseline (UET), \textit{CARE} shows dramatic improvements: +17.16\% Precision, +13.02\% Recall, +15.60\% F1-score, and +19.21\% $F_{latency}$. These substantial gains validate the effectiveness of our proposed innovations, positioning \textit{CARE} as a highly effective solution for real-world early intervention systems where both accuracy and timeliness are critical.

\subsection{Contribution Analysis of Model Components}

\begin{figure}
    \centering
    \includegraphics[width=1\linewidth]{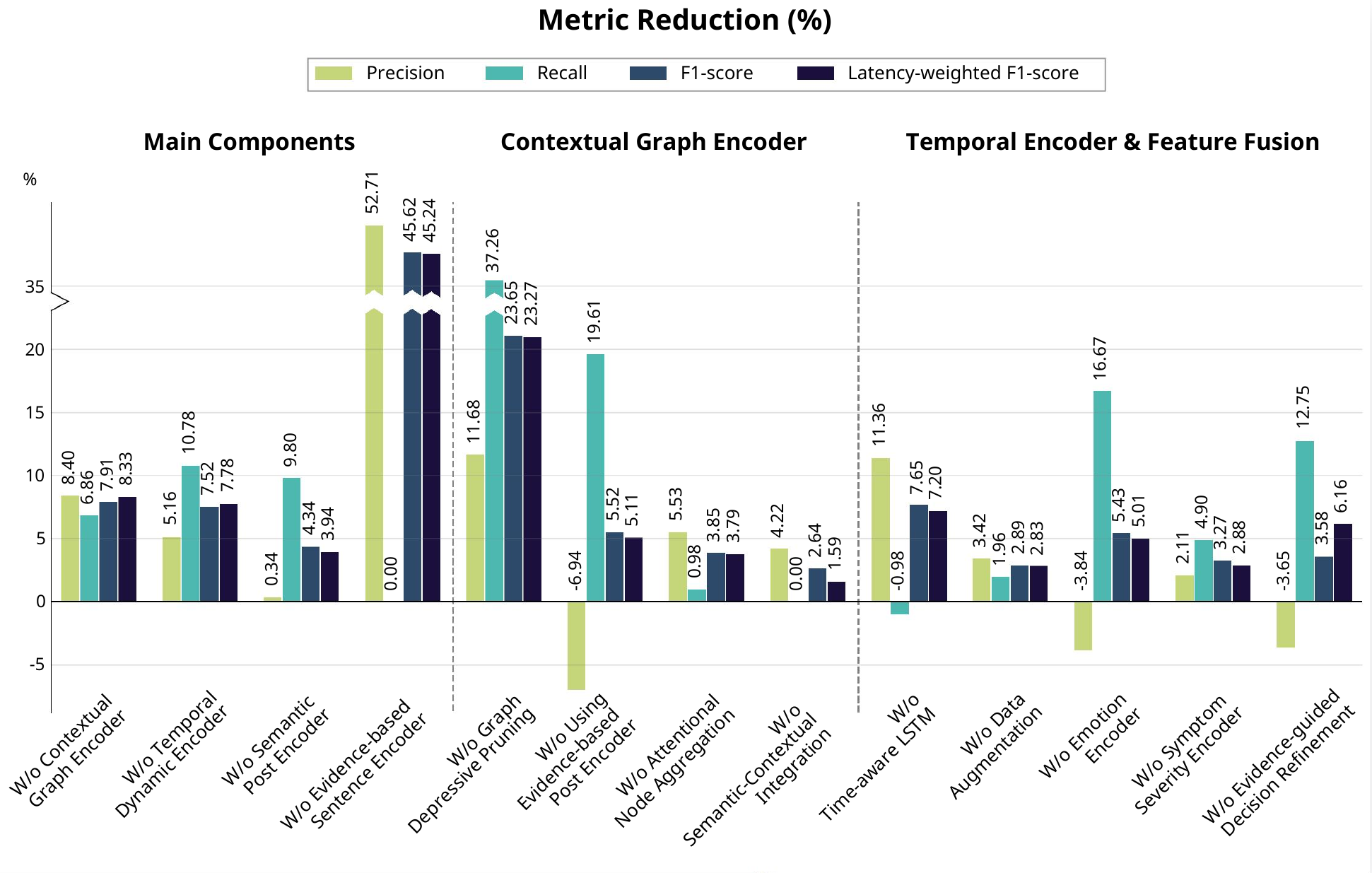}
    \caption{Ablation results of \textit{CARE} showing the performance drop (\%) compared to the full model when a given component is removed. \small{\textit{The ablation study is grouped into three categories: (1) \textbf{Main Components} - core modules forming the overall processing pipeline, where without \textit{Evidence-based Sentence Encoder} causes the largest performance reduction;
    (2) \textbf{Contextual Graph Encoder} - internal components for graph-based context modeling, with \textit{Graph Depressive Pruning} having the strongest impact; and
    (3) \textbf{Temporal Encoder \& Feature Fusion} - components modeling temporal dynamics and integrating features, where \textit{Time-aware LSTM} and \textit{Evidence-guided Decision Refinement} show the most influence.}}}
    \label{fig:ablation}
\end{figure}

We conduct comprehensive ablation experiments across three groups: (1) \textit{Main Components}, examining the core architectural modules that form the main processing pipeline; (2) \textit{Contextual Graph Encoder components}, analyzing internal mechanisms within the graph encoder module; and (3) \textit{Temporal Encoder \& Feature Fusion components}, investigating longitudinal modeling and multi-source feature integration strategies. By ablating each component in turn and analyzing the resulting impact, as shown in Figure~\ref{fig:ablation}.

\paragraph{Main Components}
All four core modules contribute with varying importance. Most critically, removing the \textit{Evidence-based Sentence Encoder}, and filtering posts by post-level depressive scores 
instead of sentence-level relevance causes a $52.71\%$ drop in \texttt{Precision}, demonstrating its role as the foundation for effective graph node representation. Removing the \textit{Contextual Graph Encoder} results in a substantial $8.33\%$ \texttt{$F_{latency}$} reduction, validating that graph-based conversational context is important. Both replacing the \textit{Temporal Dynamics Encoder}'s T-LSTM with max pooling and the \textit{Semantic Post Encoder}'s LSTM with average pooling show meaningful impacts.

\paragraph{Contextual Graph Encoder}
Within the graph encoder, most mechanisms contribute positively, though a few show marginal or inconsistent effects across metrics.
\textit{Graph Depressive Pruning} emerges as by far the most critical component, with $23.65\%$ \texttt{F1} and $37.26\%$ \texttt{Recall} reduction when processing all conversations without filtering irrelevant nodes, proving that relevance-based graph pruning is essential.
Replacing the \textit{Evidence-based Post Encoder} with fine-tuned \texttt{DepRoBERTa} for node representations significantly reduces performance, revealing that evidence-aware features better enable contextual propagation.
Besides, both replacing \textit{Attentional Node Aggregation} (GAT) with GCN and removing \textit{Semantic-Contextual Integration}'s residual connection contribute more modestly, though validating attention mechanisms and feature preservation benefits.

\paragraph{Temporal Encoder \& Feature Fusion}
Replacing \textit{Time-aware LSTM} with standard LSTM shows a notable impact when processing graph-enriched post sequences, emphasizing the importance of modeling temporal intervals between posts. The \textit{Data Augmentation} strategy provides the smallest yet consistent contribution across metrics, confirming that it enhances model generalization. Both removing the \textit{Emotion Encoder} and \textit{Symptom Severity Encoder} demonstrate their value in enriching sentence-level features before graph encoding, with the former showing particularly strong impact. Finally, removing \textit{Evidence-guided Decision Refinement} (i.e., relying solely on user scores without combining with explicit depression indicators) shows a moderate impact, demonstrating the value of incorporating explicit evidence in final predictions.

\subsection{Analysis of the Contextual Graph Encoder}

\begin{figure}
    \centering
    \includegraphics[width=\linewidth]{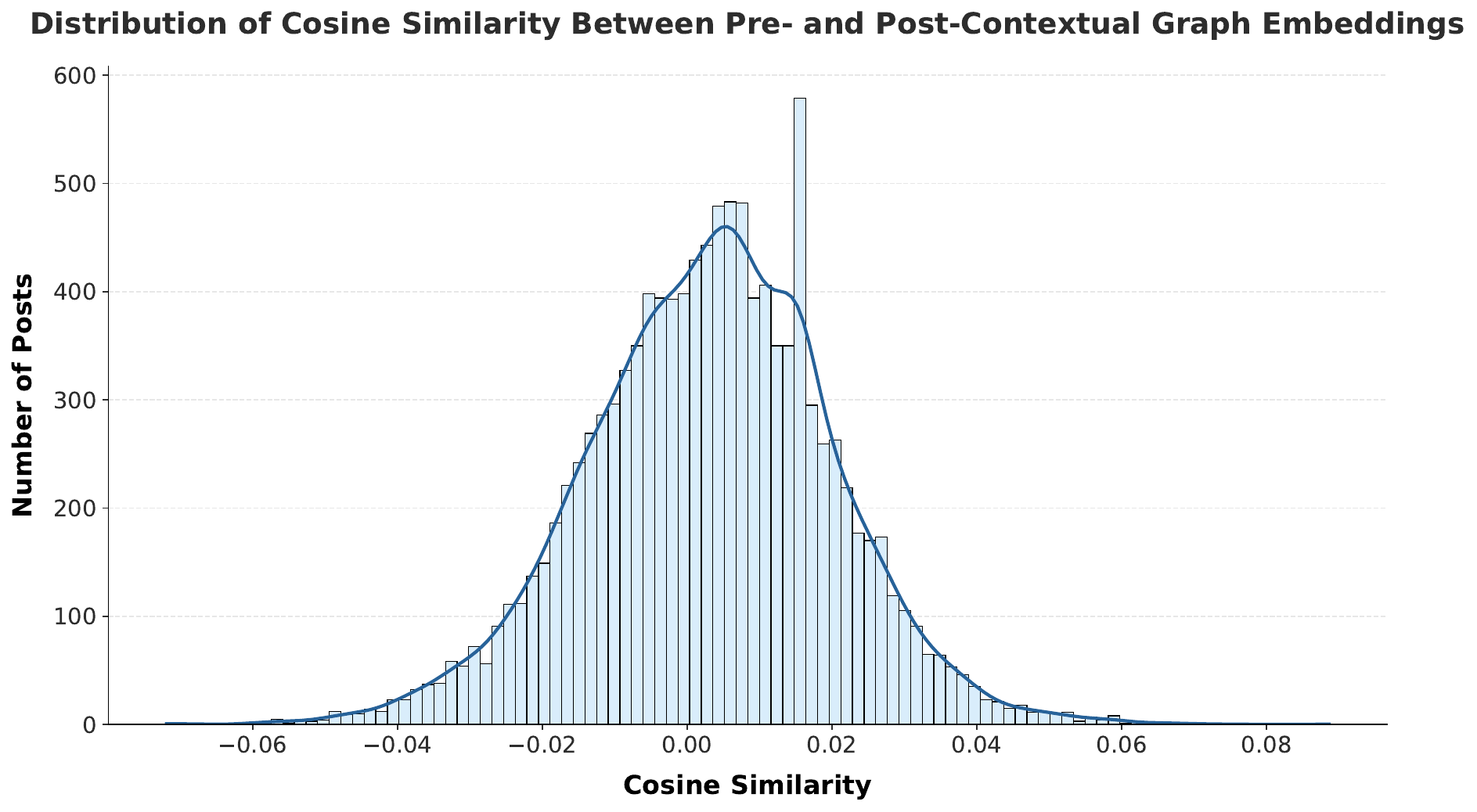}
    \caption{Cosine similarity distribution comparing post embeddings before and after processing through Contextual Graph Module.}
    \label{fig:cosine_similarity}
\end{figure}

\paragraph{Orthogonality of Contextual and Semantic Representations.}
We first validate that the \textit{Localized Contextual Graph Encoder (LCGE)} learns representations that are complementary to the \textit{Semantic Post Encoder (ESPE)}. 
Figure~\ref{fig:cosine_similarity} plots the cosine similarity distribution between the post embeddings before ($\mathbf{x}_i$) and the contextual embeddings after ($\mathbf{x}'_i$) graph encoding.
The distribution is sharply centered near zero, demonstrating geometrically distinct learned representations between the two vector spaces.
While geometric orthogonality does not guarantee information complementarity, our ablation studies (Figure~\ref{fig:ablation}) provide strong evidence that both embedding types contribute unique information (removing the Contextual Graph Encoder reduces $F_{latency}$ by 8.33\% while removing the Semantic-Contextual Integration reduces it by 1.59\%).
This distinction is expected by design: the ESPE is trained to identify semantic symptom cues based on the eRisk dataset, while the LCGE is pre-trained (Section~\ref{sec:gat_pretrain}) on an auxiliary dataset with a contextual loss to only model social interaction dynamics.
This orthogonality ensures that the \textit{Semantic-Contextual Integration} phase fuses two distinct, low-redundancy information sources, maximizing the information gain for the final prediction.

\begin{figure}
    \centering
    \includegraphics[width=\linewidth]{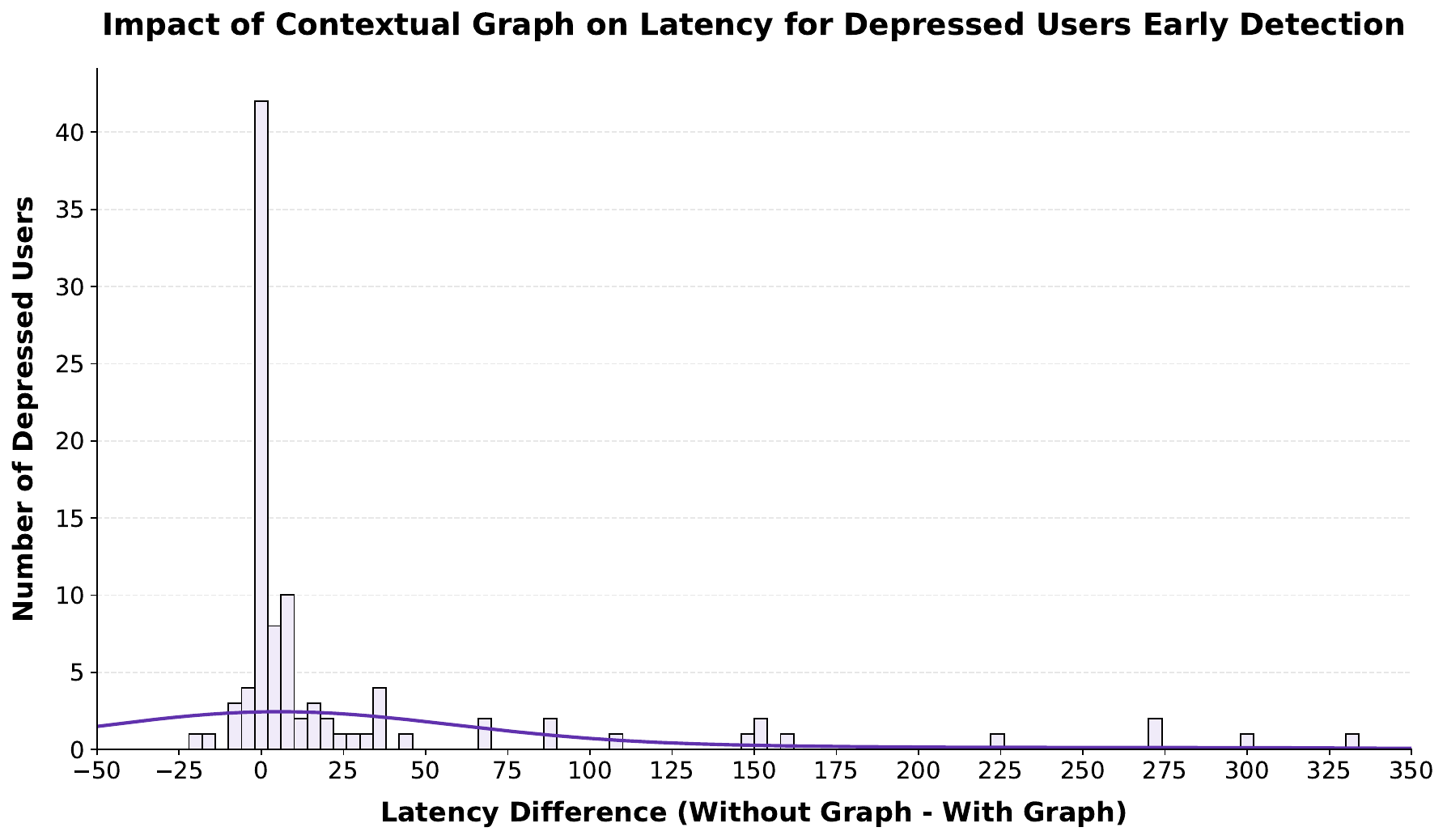}
    \caption{Distribution of latency differences for early depression detection using Contextual Graph. The differences are calculated as latency of \textit{Without} Contextual Graph minus latency of \textit{With} Contextual Graph, where positive values indicate fewer conversations needed for detection when using Contextual Graph Module.}
    \label{fig:latency_impact}
\end{figure}

\paragraph{Impact on Early Detection Latency}
This complementary contextual information directly impacts when a detection is made.
As shown in Figure~\ref{fig:latency_impact}, we analyzed the impact of the contextual module on detection latency for the 102 golden positive users.
The module significantly alters the detection time for nearly 60\% of these users (only 42 user predictions' latencies remain unchanged).
The distribution of the latency difference between relying solely on target posts versus combining with contextual information is heavily skewed positive, indicating that the vast majority of affected users are detected substantially earlier.
The long tail, with high latency differences, represents critical cases where the model without the graph module failed entirely (False Negatives), and the added context was the decisive factor in making a correct detection.

\begin{figure}
    \centering
    \includegraphics[width=1\linewidth]{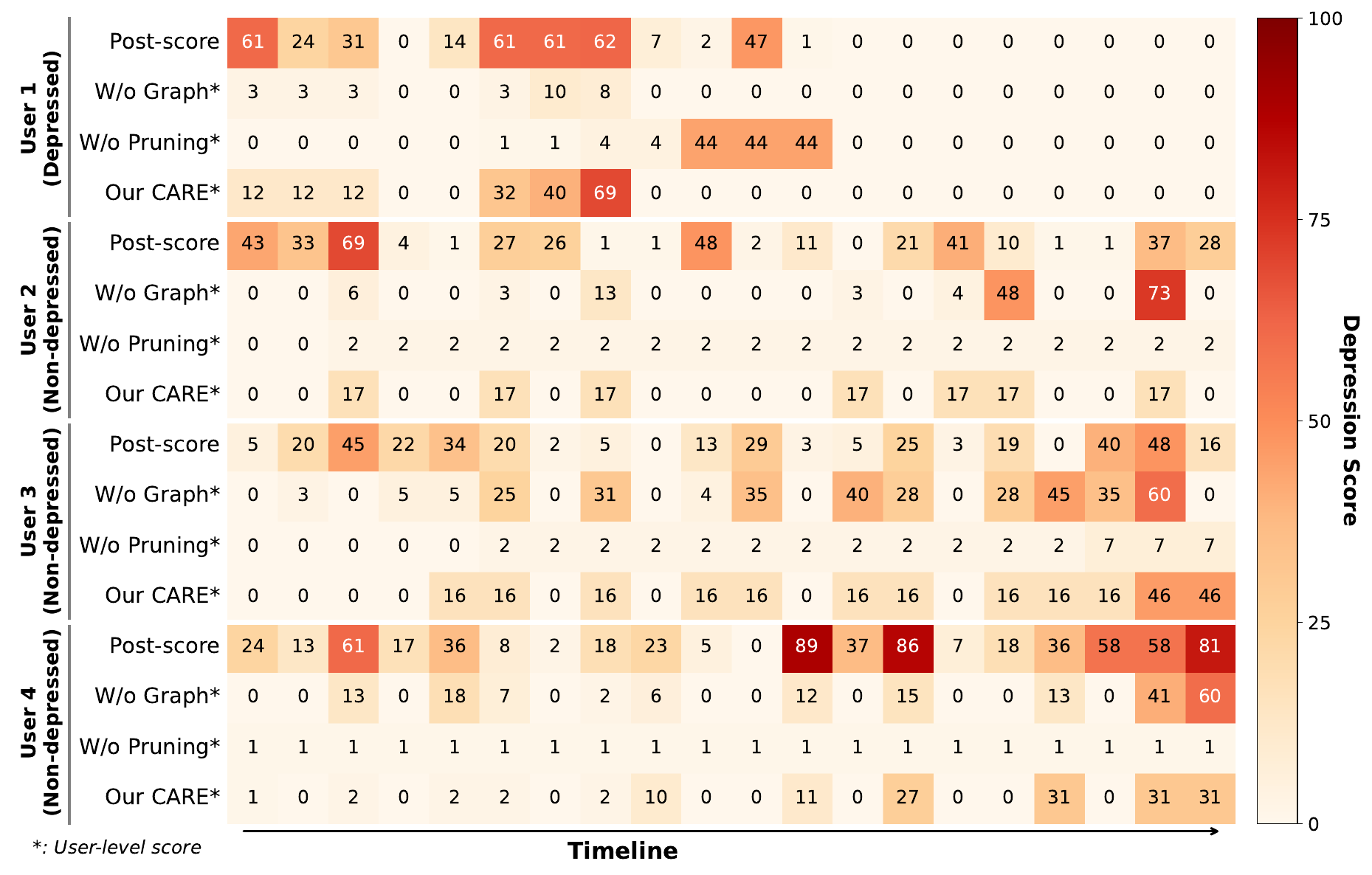}
    \caption{Longitudinal depressive score changes in four randomly selected users.A score is calculated at a time point when one makes an online post. For each subject, we arrange the predicted longitudinal scores by different ablation settings. Specifically, for each individual, from top to bottom, \small{\textit{\textbf{Post-score} setting outputs the depressive scores when assessing the post independently, using our Semantic Post Encoder;  \textbf{W/o Graph, W/o Pruning} settings output the scores using our \textbf{CARE} model with the ablation of the Contextual Graph Module and Graph Depressive Pruning, respectively; \textbf{our CARE} represents results from the proposed, full model.}}}
    \label{fig:case_studies}
\end{figure}

\paragraph{Case Studies: Context as Amplifier and Suppressor.}
Figure~\ref{fig:case_studies} illustrates the two primary mechanisms by which the contextual graph improves accuracy, by analyzing the longitudinal progress of four random users' depressive scores from different ablation settings of our model.
\textbf{First}, it acts as a signal amplifier for True Positives.
For User 1 (depressed), the raw `Post-score' from our Semantic Post Encoder shows only mild, ambiguous signals (score of about $60/100$), which the `Without Graph' model ignores, resulting in a False Negative.
Our full model CARE, however, incorporates the reinforcing conversational context, correctly interpreting the escalating severity and triggering a detection.
\textbf{Second}, the module acts as a suppressor for misleading transient signals, preventing False Positives. 
For Users 2 and 4 (non-depressed), isolated, high-scoring posts (`Post-score' of $69$ or $89/100$) mislead the `Without Graph' model into an immediate, incorrect classification. 
Our model's graph encoder analyzes the surrounding non-depressive context and neutralizes these spikes, correctly keeping the aggregated score low.
Similarly, for User 3, the `Without Graph' model accumulates an incorrect assessment of depression severity (as it ignores the post's context), leading to a false detection, while our model correctly identifies the context as not enough evidence for depression.

\subsection{Impact of the Graph Depressive Pruning}
\paragraph{Efficacy in Noise Reduction and Resource Conservation.}
The \textit{Graph Depressive Pruning} mechanism (Section~\ref{sec:pruning}) is exceptionally effective at filtering irrelevant data and optimizing resources, as quantified in Table~\ref{tab:pruning_stats}. 
The algorithm removes the vast majority of topically-irrelevant conversations entirely, eliminating $84.2\%$ of conversations for positive users and a staggering $98.6\%$ for negative users, on average for each user.
This filtering also reveals a critical insight: positive users retain $78.4\%$ depression-relevant posts, whereas negative users retain only $4.4\%$.
This almost 16-fold difference validates that depressed users engage in significantly more depressive discussions.
For the graphs that are retained, pruning remains highly effective, culling over $52\%$ of the remaining non-essential nodes (e.g., from $54.6$ to $25.9$ nodes per conversation for positive users) and reducing graph depth, thereby focusing the model on the most salient information.

\begin{table}[h!]
\centering
\caption{Data reduction statistics on average after the Graph Depressive Pruning process of the eRisk 2025 Task 2 dataset.}
\label{tab:pruning_stats}
\begin{tabular}{ll|ccc|ccc}
\toprule
\multirow{2}{*}{\textbf{User Group}} & \multirow{2}{*}{
} & \multicolumn{3}{c|}{\textbf{All Conversations}} & \multicolumn{3}{c}{\textbf{Removed Empty Convs}} \\ 
 &  & \textit{Convs} & \textit{TNodes} & \textit{\begin{tabular}[c]{@{}c@{}}Nodes\\ /Conv\end{tabular}} & \textit{\begin{tabular}[c]{@{}c@{}}Nodes\\ /Conv\end{tabular}} & \textit{\begin{tabular}[c]{@{}c@{}}Graph\\ Depth\end{tabular}} & \textit{\begin{tabular}[c]{@{}c@{}}TNodes\\ /Conv\end{tabular}} \\ \midrule
\multirow{2}{*}{\begin{tabular}[c]{@{}l@{}}Positive users\\ (102 users)\end{tabular}} & Before pruning & 397.7 & 690.1 & 54.6 & 54.6 & 5.3 & 1.7 \\
 & After pruning & 62.7 & 78.4 & 4.3 & 25.9 & 3.2 & 1.2 \\ \midrule
\multirow{2}{*}{\begin{tabular}[c]{@{}l@{}}Negative users\\ (807 users)\end{tabular}} & Before pruning & 295.0 & 432.2 & 44.4 & 44.4 & 4.7 & 1.7 \\
 & After pruning & 4.0 & 4.4 & 0.5 & 19.2 & 2.2 & 0.8 \\ \bottomrule
\multicolumn{8}{r}{\footnotesize \textit{Note: ``Conv(s)'' is abbreviation of Conversation(s).}} \\
\multicolumn{8}{r}{\footnotesize \textit{``TNodes'' is abbreviation of nodes that represent the target user's posts.}} 
\end{tabular}
\end{table}

\paragraph{Impact on Temporal Signal Accuracy}
This aggressive noise filtering is essential for preventing signal saturation and improving temporal accuracy, as illustrated in Figure~\ref{fig:case_studies}.
\textit{For depressed users (User 1)}, the `W/o Pruning' model is forced to accumulate signals from all conversations, thus the few true depressive signals are obscured by the overwhelming noise, causing the score to saturate and plateau (max 44/100), resulting in a False Negative.
In contrast, our full CARE model focuses only on depressive-relevant conversations, allowing the true signal to accumulate rapidly and trigger a correct detection (score 69).
\textit{For non-depressed users (Users 2, 3, 4)}, the `W/o Pruning' model is similarly saturated, remaining at a near-zero score (e.g., $< 8$).
This demonstrates that the model is non-responsive, failing to capture even subtle, non-depressive variations that the CARE model correctly registers (while still keeping them far below the detection threshold).

\subsection{Generalization and Transferability Analysis}
\paragraph{Experimental Scenarios}
To evaluate the generalization capability of our proposed architecture, we adapted it to the related task of \emph{Moment of Change (MoC) detection} using the ConversationMoC dataset~\citep{singh2024conversationmoc}.
This task aims to identify shifts in a user's mental state by classifying specific posts as indicative of \texttt{O} (No MoC), \texttt{IE} (Escalation), or \texttt{IS} (Switch). \texttt{IS} represents abrupt changes in an individual's emotional state, while \texttt{IE} signifies the evolving nature of mood changes. \texttt{O} indicates stability, i.e., no noticeable shifts in the user's mood.
Similar to our primary eRisk task, MoC detection is fundamentally dependent on analyzing both the temporal dynamics of a user's post history and the conversational context surrounding each post. The key difference lies in the objective: MoC classifies the type of target user's mood change at a specific moment, whereas our eRisk task performs early binary detection of a user's overall status.
Performance on this task is evaluated using the Macro-F1 score, using 10-fold cross-validation at the user-level.

\paragraph{Baseline Models}
The ConversationMoC study establishes strong baselines combining sequential and graph-based models. Their best-performing approach employs \texttt{BiLSTM+GCN} with multiplex network encoding, where \texttt{BiLSTM} captures temporal dependencies in post sequences while a two-layer Graph Convolutional Network (GCN) encodes social interactions (reply structure), emotion dynamics, and sentiment patterns through separate graph layers with shared weights.
However, a \textit{critical data limitation} affects result comparability. The ConversationMoC dataset requires re-crawling Reddit posts via their IDs, revealing that approximately one-third ($\approx 1/3$) of the original posts have since been deleted or removed.
Therefore, the comparison presented in Table~\ref{tab:moc_result} serves as a relative benchmark to assess our model's components rather than a direct comparison to the originally published results.

\paragraph{Results and Analysis}
Our proposed architecture demonstrates strong generalization, achieving the highest overall performance and validating the efficacy of its components, as shown in Table~\ref{tab:moc_result}.
Our full model, the \textit{Temporal Conversational Graph}, achieves the best \texttt{Macro-F1 score} (45.78\%), outperforming the strongest baseline, \texttt{BiLSTM+GCN (ESR)} (43.80\%).
This result highlights our model's superior ability to integrate longitudinal and conversational cues.
The \textbf{ablation studies} further confirm the contributions of our core components.
\textit{Removing the Time-aware LSTM} causes a substantial performance drop of nearly 2\% Macro-F1, confirming the necessity of adaptively adjusting memory states based on temporal intervals.
Removing the \textit{Conversational Graph} also reduces the Macro-F1 score (45.51\%), primarily by degrading performance on the IE class for almost 5\%, which suggests the graph context is crucial for identifying signals of improvement.
Finally, \textit{removing both components} yields the lowest Macro-F1 (42.74\%), confirming that the synergistic combination of our temporal and graph encoders is essential for achieving the best generalized performance on this task.

\begin{table}[h!]
\centering
\caption{\texttt{F1-score} performance (\%) of the proposed method and baselines using 10-fold cross-validation on the Moment of Change (MoC) problem, defined as classifying target user's posts into 3 classes: \textbf{O} (No MoC), \textbf{IE} (Escalation), or \textbf{IS} (Switch).}
\label{tab:moc_result}
\begin{tabular}{@{}llcccc@{}}
\toprule
\textbf{Models} & \textbf{\begin{tabular}[c]{@{}l@{}}Target\\ only$^*$\end{tabular}} & \textbf{O} & \textbf{IE} & \textbf{IS} & \textbf{Macro-F1} \\ \midrule
BiLSTM$^{\dagger}$ & Yes & \textbf{90.20 (±1)} & 19.80 (±5) & 11.30 (±4) & 40.40 (±2) \\
BiLSTM+GCN (ESR)$^{\dagger}$ & No & 89.60 (±1) & 25.00 (±9) & 16.90 (±6) & 43.80 (±2) \\ \midrule
\begin{tabular}[c]{@{}l@{}}W/o Conversational Graph\\ \& Time-aware LSTM\end{tabular} & Yes & 82.60 (±2) & 17.66 (±3) & 27.96 (±3) & 42.74 (±2) \\
W/o Time-aware LSTM & No & 82.32 (±3) & 22.46 (±7) & 26.45 (±6) & 43.74 (±3) \\
W/o Conversational Graph & Yes & 82.50 (±2) & 23.36 (±2) & \textbf{30.68 (±6)} & 45.51 (±2) \\
\textbf{CARE} (our model) & No & 82.11 (±3) & \textbf{28.27 (±5)} & 26.97 (±4) & \textbf{45.78 (±3)}
 \\ \bottomrule
\multicolumn{6}{r}{\footnotesize \textit{$^{\dagger}$ denotes baseline models from~\cite{singh2024conversationmoc}.}} \\
\multicolumn{6}{r}{\footnotesize \textit{$^*$ using only target user's posts as model input. W/o: Without. Best scores in \textbf{bold}.}} \\
\multicolumn{6}{r}{\footnotesize \textit{Baseline models serve as relative benchmarks because $1/3$ posts in the dataset have been deleted.}} 
\end{tabular}
\end{table}

\subsection{Qualitative Analysis of Model Outputs}
We analyze the performance of our \emph{CARE} model by comparing it to a sentence-based model (UET submission at eRisk 2025), which utilizes an LSTM on isolated depression-related sentences. This comparison highlights our model's sophisticated handling of longitudinal conversational data, as well as its specific limitations. Detailed user examples are available in Appendix~\ref{app:examples}.

\paragraph{Synergistic Longitudinal and Contextual Aggregation}
\emph{CARE}'s primary advantage is its ability to synthesize conversational context and longitudinal progression to capture escalating risk. The sentence-based model, lacking this capability, often misses the cumulative intensification of depressive signals.
For example (User A), our model first registered a target user's post (\textit{``I wish I could just stop existing...''}) and a subsequent reinforcing reply from another user in the same thread (\textit{``I hear you, that gray feeling is the worst''}). This \textit{conversational context} immediately amplified the aggregated risk score from $0.32$ to $0.49$. Crucially, when the target user posted again a week later (\textit{``Every day feels the same - heavy and meaningless''}), the model identified this as a \textit{temporal continuation} of the negative state, further intensifying the score to $0.68$ and triggering a correct detection. The sentence-based model, evaluating each post in isolation, only produced moderate, disconnected scores ($0.35$--$0.49$) and failed to recognize this escalating pattern.

\paragraph{Failure due to Signal Dilution from Aggregation}
The model's aggregation ability can become a liability, leading to False Negatives. This occurs when high-risk signals are ``diluted'' by surrounding low-risk content or interrupted by benign temporal updates. 
For instance (User E), high-risk posts (e.g., \textit{``my life is already falling apart''}) were sufficient for the sentence-based model to make an immediate positive prediction. However, our model aggregated these posts with contemporaneous, \textbf{low-risk context} from other comments (e.g., \textit{``I watched a short episode of a show and felt a little better.''}), which neutralized the severity and lowered the score to 0.45. Subsequently, a new, unrelated post on the \textbf{timeline} a few days later (e.g., \textit{``How long does the housing application process take?''}) further weakened the temporal signal (0.45 $\to$ 0.24), causing the model to miss the detection.

\paragraph{Shared Limitation of Situational vs. Chronic Distress}
A limitation shared by both models is the difficulty in distinguishing chronic depression from recurrent, high-intensity situational distress, leading to False Positives.  
For example (User C), a user exhibited high-intensity emotional signals \textbf{across multiple conversations}, each tied to a distinct situational stressor (first, work exhaustion, and later, a breakup). Both models misinterpreted this pattern of recurring, acute negative emotion as a chronic condition, rather than as separate, acute reactions to specific life events, resulting in an incorrect positive classification.

\section{Conclusion}\label{sec13}
In this work, we introduced CARE, a longitudinal conversational graph learning framework for early and context-aware depression risk detection from social media. CARE models both temporal and conversational dynamics by representing posts and replies as evolving conversational graphs, capturing the local message context and the long-term progression of users' mental states. To address irregular posting intervals, we designed a time-aware LSTM with an adaptive forgetting mechanism, and to mitigate data sparsity, we developed an evidence-guided pre-training strategy that enables the graph encoder to identify depressive cues from natural online interactions.

CARE achieved state-of-the-art performance on the CLEF eRisk 2025 Task 2 benchmark, reliably identifying at-risk users earlier than existing baselines. Additional experiments on the Moment of Change (MoC) dataset validated the framework's robustness and generalization. Its strength lies in integrating complementary, low-redundancy information from conversational and temporal signals, allowing the model to track the cumulative intensification of depressive indicators over time. These findings underscore that explicitly modeling the temporal–conversational structure of social media data is essential for accurate and early depression detection.

Despite its strong performance, CARE has certain limitations. First, its aggregation mechanism, while powerful, can occasionally lead to false negatives through \textit{signal dilution}, where high-risk posts are 
offset by other low-risk content shared at the same time, or by harmless updates over time.
Second, a limitation shared with other models is the difficulty in distinguishing between chronic depression and recurrent, high-intensity situational distress. CARE may misinterpret repeated acute negative emotions tied to specific traumatic events as indicators of a chronic depressive condition, leading to false positives.

Future work will explore attention mechanisms to amplify high-severity cues and incorporate external knowledge or user-level features to better contextualize life events.
Furthermore, extending CARE to other mental health conditions and analyzing broader social dynamics represents a promising research direction.

\backmatter








\section*{Declarations}

\subsection*{Funding}
The authors did not receive support from any organization for the submitted work.

\subsection*{Competing Interests}
The authors have no relevant financial or non-financial interests to disclose.

\subsection*{Data availability}
The eRisk dataset is available upon request to the eRisk organizers at \url{https://erisk.irlab.org/eRisk2025.html}. 
The ConversationMoC dataset is publicly available at \url{https://zenodo.org/records/10711636}.


\subsection*{Code availability}
Source code is available from \url{https://github.com/candleMind/care}.

\subsection*{Author contribution}
All authors contributed to the study conception and design. Material preparation, data
collection, and analysis were carried out by TPM, PAC, MHHL, DLT. Experiments and
evaluations were also performed by TPM, PAC, MHHL, DLT, DCD. The first draft of the manuscript
was written by TPM, PAC, MHHL, DLT, HQL and all authors provided feedback and revisions.
All authors read and approved the final manuscript.


\bigskip





\bibliography{refs}

\begin{appendices}

\section{Disconnected Graph Component Handling Algorithm}
This algorithm identifies disconnected components, determines their root nodes, and connects these roots directly to the submission post.
Here, $\mathcal{E}$ represents the set of reply edges in the discussion thread, where each edge $(p_i, p_j) \in \mathcal{E}$ indicates that post $p_i$ is a reply to post $p_j$.

\label{app:algo1}
\begin{algorithm}[h]
\caption{Disconnected Graph Component Handling}
\label{alg:graph_construction}
\begin{algorithmic}[1]
\Require Posts $\mathcal{P} = \{p_1, \ldots, p_n\}$, Reply edges $\mathcal{E}$, Submission post $p_s$
\Ensure Connected graph $G = (\mathcal{P}, \mathcal{E}')$
\State Initialize $\mathcal{E}' \leftarrow \mathcal{E}$
\State Identify all connected components $\mathcal{C} = \{C_1, \ldots, C_k\}$ in graph $(\mathcal{P}, \mathcal{E})$
\For{each component $C_i \in \mathcal{C}$ where $p_s \notin C_i$}
    \State Find root node $r_i$ of component $C_i$ (node with no incoming edges in $\mathcal{E}$)
    \State Add edge $(r_i, p_s)$ to $\mathcal{E}'$
\EndFor
\State \Return $G = (\mathcal{P}, \mathcal{E}')$
\end{algorithmic}
\end{algorithm}

\section{Detailed Training and Optimization Procedures}
\label{app:training_details}
This section provides the detailed implementation and loss functions for the four-stage training pipeline described in Section~\ref{sec:model_training}.

\subsection{Stage 1: Evidence-based Sentence Encoder (ESE) Training}
\label{sec:sent_training_appendix}

\paragraph{Training the Relevance-Severity Encoders.}
We train the Symptom Relevance Encoder on the CLEF eRisk 2023 and 2024 Task 1 datasets for multi-label sentence classification, determining relevance to $21$ \texttt{BDI-II} depressive symptoms. The CLEF eRisk 2023 and 2024 Task 1 datasets contain $28,025$ human-annotated sentences, including $17,414$ control sentences that relate to no symptom, representing a highly skewed dataset.
We employ binary cross-entropy (BCE) loss for multi-label classification:
\begin{equation}
\mathcal{L}_{\text{rel}} = -\frac{1}{21} \sum_{\ell=1}^{21} \left[y_\ell \log(r_\ell) + (1-y_\ell) \log(1-r_\ell)\right],
\end{equation}
where $y_\ell \in \{0,1\}$ represents the ground truth binary label for symptom $\ell$, and $r_\ell \in [0,1]$ is the predicted relevance probability.

We train the Symptom Severity Encoder on pseudo-labeled data for four severity levels, generated from the CLEF eRisk 2023 and 2024 Task 1 dataset and severity level descriptions from \texttt{BDI-II} symptom descriptions.
We leverage \texttt{Gemini 2.5 Pro}'s 
language understanding capability to assign severity level labels $\{0, 1, 2, 3\}$ through prompting.
These severity levels are normalized to reference severity scores in the range $[0, 1]$ for regression training.
We employ mean squared error loss for 21 symptoms:
\begin{equation}
\mathcal{L}_{\text{MSE}} = \frac{1}{21} \sum_{\ell=1}^{21} (se'_\ell - \hat{se}_\ell)^2,
\end{equation}
where $\hat{se}_\ell \in [0,1]$ represents the ground truth normalized severity score for symptom $\ell$, and $se'_\ell \in [0,1]$ is the predicted severity score.

\textbf{a. Adaptive Regression Contrastive Learning.}
We propose a contrastive learning technique for the regression problem in the Severity Encoder to accelerate model convergence and improve model performance.
Contrastive learning pulls features of similar-labeled objects closer while pushing apart features of dissimilar-labeled objects~\citep{khosla2020supervised}. 
While contrastive learning has been widely applied to improve classification performance, applying it to regression presents challenges due to the inability to clearly define positive and negative labels.
We therefore propose \textit{a new contrastive learning approach for regression problems}, inheriting the concept that objects with similar labels should be pulled closer (extracting similar features) while objects with increasingly dissimilar labels should differ increasingly.

In this problem, \textit{label similarity is defined by two factors}: the overlap ratio of two items' relevant symptom sets, and the proximity of severity scores for overlapping symptoms.
The comparison item set consists of randomly sampled items from each symptom with varying severity levels, to minimize computational costs.
The contrastive loss for sentence $i$ is calculated on its projected severity sentence embedding on a lower 128-dimension $\textbf{v}^{s_{\text{lowdim}}}_i$, as the vector similarity metric becomes more indifferent in a high-dimensional vector space:
\begin{equation}
\begin{aligned}
&\mathcal{L}_{C_i} = -\log \frac{\sum_{j \in \text{Anchors}} w_{ij} \cdot e^{\text{sim}(\textbf{v}^{s_{\text{lowdim}}}_{i}, \textbf{v}^{s_{\text{lowdim}}}_{j})/\tau}}{\sum_{k \in \text{Anchors}} e^{\text{sim}(\textbf{v}^{s_{\text{lowdim}}}_{i}, \textbf{v}^{s_{\text{lowdim}}}_{k})/\tau}},\\
&\textbf{v}^{s_{\text{lowdim}}}_{i} = \textbf{v}^{s}_{i} \mathbf{W}_{\text{lowdim}} + \mathbf{b}_{\text{lowdim}},
\end{aligned}
\end{equation}
where the weight $w_{ij} \in [0,1]$ combines symptom overlap and severity proximity:
\begin{equation}
w_{ij} = \frac{|\text{symp}_i \cap \text{symp}_j|}{|\text{symp}_i \cup \text{symp}_j|} \cdot \frac{\beta}{\frac{1}{|\text{symp}_i \cap \text{symp}_j|} \sum_{l \in \text{symp}_i \cap \text{symp}_j} |se_{i,l} - se_{j,l}| + \beta}.
\end{equation}
Here, $\mathbf{W}_\text{lowdim} \in \mathbb{R}^{d_{\text{bert}} \times 128}$ and $\mathbf{b}_\text{lowdim} \in \mathbb{R}^{128}$ are learnable parameters, $\text{symp}_i \subseteq \{\ell_1,\ldots,\ell_{21}\}$ denotes the set of relevant symptoms for sentence $i$, $se_{i,k} \in [0,1]$ is the severity score for symptom $k$ in sentence $i$, $\text{sim}(\mathbf{v}_i, \mathbf{v}_j)$
denotes cosine similarity between severity embedding vectors $\mathbf{v}_i$ and $\mathbf{v}_j$, $\tau > 0$ is a temperature parameter controlling the concentration of the distribution, $\beta > 0$ is a parameter controlling the influence of the severity difference, and $\text{Anchors}$ represents the fixed set of randomly sampled anchor sentences used for comparison.

We propose an Adaptive Loss mechanism to accelerate model convergence by assigning high weight to contrastive loss early in training to improve convergence speed, and then gradually reduce contrastive weight to avoid extremes and overfitting.
This addresses the challenge of multiple losses converging at different rates, which leads to suboptimal learning.
The severity branch loss at epoch $t$ is:
\begin{equation}
\begin{aligned}
    \mathcal{L}_{\text{sev}_t} &= \mathcal{L}_{\text{MSE}} + \mathcal{L}_C \cdot \text{Ratio}_t, \\
    \text{Ratio}_t &= \frac{\mathcal{L}_{\text{MSE}}}{\mathcal{L}_C} \cdot (\text{initial\_rate})^{t-1},
\end{aligned}
\end{equation}
where $\text{initial\_rate} \in (0,1)$ is a decay factor controlling how quickly the contrastive loss weight diminishes, and $\text{Ratio}_t$ represents the adaptive weight for the contrastive loss at epoch $t$, initialized based on the ratio of the two loss magnitudes to ensure balanced optimization and avoid extremes and overfitting.

\textbf{b. Multi-task Learning.}
Multi-task learning serves two purposes in early depression prediction.
First, since both tasks relate to depression symptoms, we can leverage the shared frozen Depressive Pattern Extractor backbone to preserve depressive information extraction capability, avoid overfitting on small datasets, and conserve training resources.
Second, the Symptom Relevance Encoder's output activates Symptom Severity Encoder training, improving label balance by filtering a large volume of depressive symptom-irrelevant sentences, addressing class imbalance between the irrelevant class and 21 symptom classes while removing severity training data noise.
The severity branch thus focuses on distinguishing severity levels among 21 symptoms, making learning more efficient.

\textbf{c. Curriculum Learning.}
We train the two branches independently, freezing the Symptom Relevance Encoder after training with $\mathcal{L}_{\text{rel}}$, before continuing Symptom Severity Encoder training with $\mathcal{L}_{\text{sev}}$ for two primary reasons.
First, simultaneous training would lead to suboptimal model performance because of the disparity between the convergence rates of the two branches, as they use different losses.
Second, because the relevance branch's output activates the severity branch, the relevance branch requires stable performance before the severity branch training begins.

\paragraph{Training the Emotion Encoder.}
To learn emotion features related to depression, we finetune \texttt{RoBERTa-base-go-emotion} base model for seven emotions on the SuperEmotion dataset~\citep{junque2025super}, which contains over 439,000 unique sentences with seven distinct labels directly related to user mental states.
We employ BCE loss for multi-label classification:
\begin{equation}
\mathcal{L}_{\text{emotion}} = -\frac{1}{7} \sum_{\ell=1}^{7} \left[y_\ell \log(e_\ell) + (1-y_\ell) \log(1-e_\ell)\right],
\end{equation}
where $y_\ell \in \{0,1\}$ represents the ground truth binary label for emotion $\ell$, and $e_\ell \in [0,1]$ is the predicted emotion probability.

\subsection{Stage 2: Semantic Post Encoder Training}
The Post Encoder is trained for two purposes: first, to focus on aggregating depression-related information at the post level, thereby transferring knowledge to subsequent modules for more efficient learning; second, to use this post model to create a conversational pseudo-label at post-level dataset for the subsequent graph pre-training phase.
For these purposes, a Multilayer Perceptron (MLP) layer is added to produce a depressive score $s_{\text{depress}_i}$ for each post $i$:
\begin{equation}
s_{\text{depress}_i} = \text{MLP}(\mathbf{x}_i) \in [0,1].
\end{equation}

We train the model on DepTweet~\citep{kabir2023deptweet} and DepSeverity~\citep{naseem2022early} datasets with depression severity labels (nearly 35,000 non-depressed/minimum depression posts, and 8,757 posts with higher depression levels, including mild, moderate, and severe levels).
Model input consists of sentence embeddings $\{\mathbf{x}_{i,j}\}$ from the ESE module, which remains frozen during post encoder training to preserve learned information.
Training employs both BCE and MSE losses operating on the same probability output $s_{\text{depress}_i}$, enabling the model to learn both clear class boundaries for reliable binary depression classification and fine-grained severity distinctions for nuanced depression assessment.
The BCE loss focuses on clear binary discrimination between depressive and non-depressive posts by applying a 0.5 threshold:
\begin{equation}
\mathcal{L}_{\text{BCE}} = -\left[y_{\text{binary}} \log(s_{\text{depress}_i}) + (1-y_{\text{binary}}) \log(1-s_{\text{depress}_i})\right],
\end{equation}
where $y_{\text{binary}} \in \{0,1\}$ indicates whether the post is depressive (combining mild, moderate, severe classes as 1) or non-depressive (0). The MSE loss captures the ordinal relationship between severity levels by training on continuous regression targets:
\begin{equation}
\mathcal{L}_{\text{MSE}} = (s_{\text{depress}_i} - y_{\text{regression}})^2,
\end{equation}
where regression labels $y_{\text{regression}} \in [0,1]$ are mapped from severity classes: \{non-depressed/minimum: 0.0, mild: 0.6, moderate: 0.75, severe: 1.0\}.

The combined loss is calculated with $\lambda \in \mathbb{R}^+$ is a balancing hyperparameter:
\begin{equation}
\mathcal{L}_{\text{post}} = \mathcal{L}_{\text{BCE}} + \lambda \mathcal{L}_{\text{MSE}}.
\end{equation}

\subsection{Stage 3: Contextual Graph Encoder Pre-training}
\paragraph{Creating a Dataset for Better Pre-training the Graph Encoder}
To facilitate supervised contextual-based depression prediction, we need a dataset comprising conversations with binary post-level labels for the target user's posts, indicating whether that post shows the target user is depressed within that context.
We leverage user depressive labels combined with post encoder model predictions to create post-level labels. 
The dataset creation follows four steps:

\textbf{Step 1 - User Matching:}
Following eRisk's labeling protocol~\citep{losada2016test}, we search depression-related subreddits for explicit self-diagnosis statements and identify users who have made such statements, then manually review the matched posts to verify genuine self-disclosure.

\textbf{Step 2 - Conversation Crawling:} For each user, we crawl their complete conversation history from the user's profile.

\textbf{Step 3 - Post-level Pseudo-labeling:} For each user, construct their graphs and pass through the trained Semantic Post Encoder to obtain \textit{target posts' depression scores} and perform \textit{graph pruning} to extract depressive-relevant target posts. Apply the following labeling rules based on user-level label $y_{\text{user}}$:
\begin{itemize}
\item If $y_{\text{user}} = 0$: Assign label \texttt{non-depressive} to all target posts.
This resembles the difficult cases where the user participated actively in depressive conversations, but is not depressive themselves.
\item If $y_{\text{user}} = 1$: 
    \begin{itemize}
    \item For unpruned target posts: Assign label \texttt{depressive} if $s_{\text{depress}_i} > 0.8$ (high-confidence depressive), assign label \texttt{non-depressive} if $s_{\text{depress}_i} < 0.2$ (high-confidence non-depressive), discard if $0.2 \leq s_{\text{depress}_i} \leq 0.8$ (uncertain).
    \item For pruned target posts (depression-irrelevant): Assign label \texttt{non-depressive}.
    \end{itemize}
\end{itemize}

\textbf{Step 4 - Dataset Balancing:} Select all posts with label \texttt{depressive} and randomly sample twice that number for \texttt{non-depressive} labeled posts to create the final conversational dataset. This 1:2 positive-negative ratio balances the dataset while reflecting realistic class distributions.

\paragraph{The Loss Function for the Contextual Graph Encoder}
With the pre-training dataset $\mathcal{D}_{\text{pre}}$ (containing $N$ pseudo-labeled posts) established, we define the contextual loss.
For a given target post $p_i$ within its conversational graph $c_k$, the \textit{Contextual Graph Encoder} $f_{\text{graph}}$ produces an aggregated contextual representation $\mathbf{x'}_i = f_{\text{graph}}(c_k, p_i)$, which is then passed through a prediction head to produce a probability $y_i$. The pre-training task is to minimize the BCE loss between prediction $y_i$ and the post's pseudo-label $\hat{y}_i \in \{0, 1\}$:
\begin{equation}
    \begin{aligned}
        \mathcal{L}_{\text{context}} &= - \frac{1}{N} \sum_{i=1}^{N} \left[ y_i \log(\hat{y}_i) + (1 - y_i) \log(1 - \hat{y}_i) \right], \\
        y_i &= \sigma(\mathbf{x'}_i \mathbf{W}_{\text{ctx}} + b_{\text{ctx}}).
    \end{aligned}
\end{equation}
Here, $\sigma$ denotes the sigmoid function, $\mathbf{W}_{\text{ctx}} \in \mathbb{R}^{d_{\text{bert}} \times 1}$ and $b_{\text{ctx}} \in \mathbb{R}$ are the learnable weight matrix and bias vector, respectively, for the contextual prediction head.

This objective explicitly forces the GAT to learn attention patterns that isolate and aggregate conversational cues most relevant for predicting the target user's contextual depressive state, thereby learning the intended social dynamics.

\subsection{Stage 4: Temporal Dynamics Encoder Training}
\paragraph{The Loss Function for the Temporal Dynamics Encoder}
The augmentation process creates an augmented dataset $\mathcal{D}_{\text{aug}}$ consisting of $M$ samples. Each timeline sample $\mathcal{C}_j$ has a corresponding binary label $y_j \in \{0, 1\}$.
The model $f_{\text{user}}$ processes the sequence of target posts in $\mathcal{C}_j$ to produce a final user-level depression probability $\hat{y}_j$.
The model is trained to minimize the BCE loss between the predicted probabilities and the ground-truth sample labels:
\begin{equation}
    \mathcal{L}_{\text{user}} = - \frac{1}{M} \sum_{j=1}^{M} \left[ y_j \log(\hat{y}_j) + (1 - y_j) \log(1 - \hat{y}_j) \right].
\end{equation}

\section{Example Summaries}
\label{app:examples}

To illustrate our analysis, we provide conversation examples for several users (User A-E). Each example shows the user's submissions and comments, and we track the model's step-wise depression prediction scores chronologically based on the temporal sequence of these conversations. The highlighted scores indicate the predictions from the two models: \colorbox{red!50}{(score)} represent the prediction from the sentence-based model (our previous UET submission model at CLEF eRisk 2025 shared task) at each timestep, while \colorbox{blue!50}{(score)} represents the prediction from our Temporal Conversational Graph model, which is updated after each conversation.\\
\textit{The content in some text has been shortened by replacing with ...\\
The posts or comments in conversation have been shortened by replacing with (...)}
\bigskip 

\noindent 
{\normalsize \colorbox{green!49}{\textbf{User A - Depressed user}}}

{\footnotesize
\begin{alltt}
\{
"\colorbox{yellow!49}{\textbf{submission}}": \{
    "\textbf{target}": "true",
    "\textbf{submission\_id}": "post\_7",
    "\textbf{title}": "I don't know how much longer I can keep pretending I'm okay",
    "\textbf{body}": "... I wish I could just stop existing for a while and rest.\colorbox{red!47}{(0.4778)} Everything feels 
    heavy all the time.\colorbox{red!48}{(0.4805)}",
    "\textbf{created\_utc}": "2019-04-14 22:03:24 UTC"
  \},
"\textbf{comments}": [ (...)
    \{
       "\textbf{target}": "false",
       "\textbf{comment\_id}": "cmt\_9",
       "\textbf{body}": "I hear you, that gray feeling is the worst. Have you talked to anyone else? 
       Sometimes getting help is the only way to break the cycle.",
       "\textbf{created\_utc}": "2019-04-14 23:09:11 UTC",
       "\textbf{parent\_id}": "post\_7"
    \}
    ] \colorbox{blue!34}{(0.4908)}
\}
\{
"\colorbox{yellow!49}{\textbf{submission}}": \{
    "\textbf{target}": "false",
    "\textbf{submission\_id}": "post\_29",
    "\textbf{title}": "It's getting hard to find a reason to get up.",
    "\textbf{body}": "... I've mentioned to my family that I'm struggling with my mood, but I don't think 
    they really get how deeply this apathy is setting in. Does anyone else struggle with this kind 
    of emotional flatness?",
    "\textbf{created\_utc}": "2019-04-16 09:37:49 UTC"
  \},
 "\textbf{comments}": [ (...)
    \{
       "\textbf{target}": "true",
       "\textbf{comment\_id}": "cmt\_10",
       "\textbf{body}": "Every day feels the same -- heavy and meaningless.\colorbox{red!47}{(0.4660)} I don't even know what
       the point is anymore.\colorbox{red!45}{(0.4509)} I just wish I could stop feeling like this.\colorbox{red!46}{(0.4555)}",
       "\textbf{created\_utc}": "2019-04-21 19:02:10 UTC",
       "\textbf{parent\_id}": "cmt\_9",
    \}
    ] \colorbox{blue!68}{(0.6852)}
\}

\end{alltt}
}
\textbf{Summary for User A:} \\
\noindent 
{\normalsize
\fbox{%
\parbox{0.95\linewidth}{%

\textbf{Ground Truth:} \hspace{3.9cm} Depressed (1) \\
\textbf{Sentence-based Model Prediction:} \hspace{0.5cm} Non-depressed (0) \\
\textbf{Temporal Graph Model Prediction:} \hspace{0.25cm} Depressed (1)
}%
}
}
\bigskip 

\bigskip 

\noindent
{\normalsize \colorbox{green!49}{\textbf{User C - Non-depressed user}}}
{\footnotesize
\begin{alltt}
\{
  "\colorbox{yellow!49}{\textbf{submission}}": \{
    "\textbf{target}": "true",
    "\textbf{submission\_id}": "post\_10",
    "\textbf{title}": "I'm going through a period of feeling down in life",
    "\textbf{body}": "...Lately, I've been feeling completely drained and like nothing really matters. 
    \colorbox{red!51}{(0.5109)} Work has been exhausting lately, and it's starting to take a toll on me. It kills me,
    it really does.\colorbox{red!60}{(0.6015)} I don't know why I keep going, but somehow I do.\colorbox{red!32}{(0.3221)} Maybe this 
    is just a shitty phase, I guess, and I'll eventually get out of it, but it feels endless 
    right now.\colorbox{red!45}{(0.4453)}"
    "\textbf{created\_utc}": "2024-04-18 08:09:32 UTC",
  \},
  "\textbf{comments}": [ (...)
    \{
      "\textbf{target}": "true",
      "\textbf{comment\_id}": "post\_10",
      "\textbf{body}": "When you need help the most, it sometimes doesn't show up right away, but I know 
      this is just a temporary challenge.",
      "\textbf{created\_utc}": "2024-04-18 15:23:02 UTC",
      "\textbf{parent\_id}": "24QWylx"
    \}
  ] \colorbox{blue!50}{(0.4996)}
\},
\{
  "\colorbox{yellow!49}{\textbf{submission}}": \{
    "\textbf{target}": "true",
    "\textbf{submission\_id}": "post\_5",
    "\textbf{title}": "I regret falling in love",
    "\textbf{body}": "...I was devastated but I ok.\colorbox{red!44}{(0.4352)}...No one will respond to this problem
    and I'll probably hate myself but I needed it off my chest...please help me...what should 
    I do?? \colorbox{red!54}{(0.5448)}" 
    "\textbf{created\_utc}": "2024-05-08 01:58:24 UTC"
  \},
  "\textbf{comments}": [ (...)
    \{
      "\textbf{target}": "false",
      "\textbf{comment\_id}": "cmt\_7",
      "\textbf{body}": "...I completely understand the pain of really liking someone and it not being
      mutual... So just hold on and process your emotions because you will be just fine in the 
      end even if it hurts now.",
      "\textbf{created\_utc}": "2024-05-08 02:14:39 UTC",
      "\textbf{parent\_id}": "post\_5"
    \}
  ] \colorbox{blue!52}{(0.5215)}
\},
\{
  "\colorbox{yellow!49}{\textbf{submission}}": \{
    "\textbf{target}": "true",
    "\textbf{user\_id}": "user\_5",
    "\textbf{submission\_id}": "post\_12",
    "\textbf{title}": "I can't stop thinking about them",
    "\textbf{body}": "It's been three weeks since we broke up and I still can't focus on anything.\colorbox{red!30}{(0.3002)}
    Every night I end up crying myself to sleep, replaying every moment in my head.
    \colorbox{red!55}{(0.5503)} I know it's just heartbreak and I'll move on someday, but right now it feels like 
    I've lost a part of myself...I feel so empty and tired.\colorbox{red!54}{(0.5409)} Does anyone else feel like
    this after losing someone they loved?",
    "\textbf{created\_utc}": "2024-05-11 03:41:10 UTC"
  \},
  "\textbf{comments}": [ (...) ] \colorbox{blue!73}{(0.7289)}
\}

\end{alltt}
}
\textbf{Summary for User C:} \\
\noindent 
{\normalsize
\fbox{%
\parbox{0.95\linewidth}{%

\textbf{Ground Truth:} \hspace{3.9cm} Non-Depressed (0) \\
\textbf{Sentence-based Model Prediction:} \hspace{0.5cm} Depressed (1) \\
\textbf{Temporal Graph Model Prediction:} \hspace{0.25cm} Depressed (1)
}%
}
}
\bigskip 

\bigskip 

\noindent
{\normalsize \colorbox{green!49}{\textbf{User E - Depressed user}}}
{\footnotesize
\begin{alltt}
\{
  "\colorbox{yellow!49}{\textbf{submission}}": \{
    "\textbf{target}": "true",
    "\textbf{submission\_id}": "post\_25",
    "\textbf{title}": "My parents ignoring my ADHD, and the neurotypical focus in schools ruined my life.", 
    "\textbf{body}": "... I'm finally going back on meds, but my life is already falling apart.\colorbox{red!69}{(0.6906)}
    ... I feel lost and confused in a world that was meant to torture me.\colorbox{red!78}{(0.7848)}",
    "\textbf{created\_utc}": "2022-04-13 19:35:29 UTC"
  \},
  "\textbf{comments}": [ (...)
    \{
      "\textbf{target}": "true",
      "\textbf{comment\_id}": "cmt\_19",
      "\textbf{body}": "... I managed to eat breakfast this morning.\colorbox{red!21}{(0.2103)} I went for a short walk 
      outside.\colorbox{red!18}{(0.1805)} Tried to clean my desk, but got distracted quickly.\colorbox{red!32}{(0.3204)} I watched 
      a short episode of a show and felt a little better.\colorbox{red!27}{(0.2756)}",
      "\textbf{created\_utc}": "2022-04-13 20:24:12 UTC",
      "\textbf{parent\_id}": "cmt\_18"
    \}
  ] \colorbox{blue!46}{(0.4552)}
\},
\{
  "\colorbox{yellow!49}{\textbf{submission}}": \{
    "\textbf{target}": "true",
    "\textbf{submission\_id}": "post\_28",
    "\textbf{title}": "How long does the housing application process take?",
    "\textbf{body}": "This is my first time living on campus, so I am pretty new to the process. Put in
    my application for an on-campus apartment a few weeks ago, and got confirmation right then. 
    Been waiting for a lease since then, about how long does it take to get one? I'm getting
    worried that I did something wrong or didn't get accepted or something. Should I call 
    the housing department or is this normal?\colorbox{red!40}{(0.3998)}",
    "\textbf{created\_utc}": "2022-04-18 17:28:43 UTC",
  \}
  "\textbf{comments}": [ (...),
    \{
      "\textbf{target}": "true",
      "\textbf{type}": "comment",
      "\textbf{body}": "that's what I was most surprised about",
      "\textbf{created\_utc}": "2022-07-25 22:55:03 UTC",
      "\textbf{parent\_id}": "post\_28"
    \}
  ] \colorbox{blue!22}{(0.2224)}
\}
\end{alltt}
}
\textbf{Summary for User E:} \\
\noindent 
{\normalsize
\fbox{%
\parbox{0.95\linewidth}{%

\textbf{Ground Truth:} \hspace{3.9cm} Depressed (1) \\
\textbf{Sentence-based Model Prediction:} \hspace{0.5cm} Depressed (1) \\
\textbf{Temporal Graph Model Prediction:} \hspace{0.25cm} Non-Depressed (0)
}%
}
}



\section{Training Environment and Hyperparameters Configurations}
\label{sec:appendix-config}

This appendix details the computational environments, software stacks, and hyperparameter configurations used for training and evaluating all baseline models.
\subsection{Hardware and Software Environment}
\label{appendix-env}

A Linux server was used for the experiments and was configured with the following specifications:
\begin{itemize}[noitemsep]
    \item CPU: Intel(R) Xeon(R) CPU @ 2.00GHz
    \item GPU: $2\times$ NVIDIA Tesla T4 GPUs (16GB VRAM each)
    \item RAM: 32GB Memory
    \item Storage: 128GB
\end{itemize}

The software configurations are:
\begin{itemize}[noitemsep]
    \item Operating System: Ubuntu 22.04 LTS
    \item CUDA Version: 12.6
    \item Python: 3.11.11
    \item PyTorch: 2.6.0+cu124
    \item HuggingFace Transformers: 4.51.3
    \item SentenceTransformers: 3.4.1
    \item PEFT: 0.14.0
    \item spaCy: 3.8.5, with \texttt{en\_core\_web\_sm} model for sentence segmentation
    \item Additional Python packages: HuggingFace datasets 3.6.0, scikit-learn 1.2.2, Pandas 2.2.3, SciPy 1.15.2, NumPy 1.26.4, Matplotlib 3.7.2, plotly 5.24.1, Beautiful Soup 4.13.3, pytrec\_eval  0.5. 
\end{itemize}

\subsection{Model-Specific Hyper-parameters}
\subsubsection{Post-level Aggregator}
\label{appendix-sup}
This module is pre-trained in a single-post setting to aggregate sentence-level features into robust node embeddings for the subsequent graph encoding stage. LSTM and Feature Fusion configurations are:
\begin{itemize}[noitemsep]
    \item Aggregation Model: \textbf{LSTM} (Long Short-Term Memory)
    \item Input Size: $1024$
    \item Hidden Size: $1024$
    \item Number of Layers: $1$
    \item Dropout: $0.1$
    \item Initial Feature Mapping: $\text{Linear}(d_{emotion} + d_{severities}, 256)$
    \item Feature Dimension Note: $d_{emotion} = 7$, $d_{severities} = 21$.
    \item Feature Fusion Layer: $\text{Linear}(1024+256, 1024)$
\end{itemize}

The optimization parameters are listed below:
\begin{itemize}[noitemsep]
    \item Optimizer: AdamW
    \item Learning rate: $2e-4$
    \item LR scheduler: \texttt{OneCycleLR}
    \item Weight decay: $5e-3$
\end{itemize}

Output Classification Head and Training Setup:
\begin{itemize}[noitemsep]
    \item Head Structure: Multi-Layer Perceptron (MLP)
    \item Hidden Layer Size: $512$
    \item Activation Function: \texttt{LeakyReLU}
    \item MLP Dropout: $0.1$
    \item Loss function: \texttt{BCEWithLogitsLoss}
    \item Batch size: $64$
    \item Epoch: $50$
\end{itemize}

\subsubsection{Contextual Graph}
The following describes the configuration for the
Contextual Graph module:

GNN Layer and Feature Integration:
\begin{itemize}[noitemsep]
    \item Model Type: \textbf{GATv2Conv} (Graph Attention Network v2)
    \item Node Feature Input Dimension: $1024$
    \item Hidden Dimension: $128$
    \item Number of Attention Heads: $8$
    \item Number of Layers: $1$
    \item Dropout: $0.1$
\end{itemize}

Graph Classification Head and Training Setup:
\begin{itemize}[noitemsep]
    \item Head Structure: Multi-Layer Perceptron (MLP)
    \item Input Dimension: $1024$ ($128 \times 8$)
    \item Hidden Layer Size: $512$
    \item Activation Function: \texttt{ReLU}
    \item MLP Dropout: $0.1$
    \item Optimizer: AdamW
    \item Learning rate: $1.5e-4$
    \item Batch size: $4$
    \item Epochs: $50$
    \item Loss function: \texttt{BCEWithLogitsLoss}
\end{itemize}

\subsubsection{Temporal Dynamics Encoding}
\label{appendix-cluster}
The input features for the user-level model are processed as follows:
\begin{itemize}[noitemsep]
    \item Feature Combination: Concatenation of GAT Output and Post-Level Output.
    \item Fusion Layer: $\text{Linear}(1024 + 1024, 1024)$.
    \item Input Feature Size: $1024$.
    \item Normalization: $\text{LayerNorm}(1024)$ 
\end{itemize}

The user-level sequential model is configured as follows:
\begin{itemize}[noitemsep]
    \item Model Type: T-LSTM (Time-aware LSTM)
    \item Hidden Size: $1024$ 
    \item Number of Layers: $1$ 
    \item Bidirectional: False
    \item Dropout: $0.1$ 
    \item Time Encoding: Uses Time Deltas directly as input.
\end{itemize}

Classification Head and Training Setup:
\begin{itemize}[noitemsep]
    \item Classifier Hidden Dimension: $128$
    \item Activation Function: \texttt{GELU}
    \item MLP Dropout: $0.1$
    \item Optimizer: AdamW
    \item Learning rate: $1e-5$ 
    \item Weight decay: $1e-3$ 
    \item Loss function: \texttt{BCEWithLogitsLoss}
    \item Epochs: $40$
    \item Effective Batch Size: $8$
\end{itemize}
\subsection{Training Time}
On average, training modules in our model take:
\begin{itemize}[noitemsep]
    \item \textbf{Post-level Aggregator}: 1-1.5 hours.
    \item \textbf{Contextual Graph}: approximately 10-30 minutes.
    \item \textbf{Temporal Dynamics Encoding}: approximately 1 hours for training.
\end{itemize}

\section{Overview of Depressive Symptoms}
\label{sec:appendix-symptoms}

This section outlines the 21 core depressive symptoms derived from the \textbf{Beck Depression Inventory-II (BDI-II)} that were utilized in our study, specifically within the eRisk 2025 Task 1 dataset.

The 21 BDI-II symptoms included in this study are:
\begin{itemize}
    \item Sadness
    \item Pessimism
    \item Past Failure
    \item Loss of Pleasure
    \item Guilty Feelings
    \item Punishment Feelings
    \item Self-Dislike
    \item Self-Criticalness
    \item Suicidal Thoughts or Wishes
    \item Crying
    \item Agitation
    \item Loss of Interest
    \item Indecisiveness
    \item Worthlessness
    \item Loss of Energy
    \item Changes in Sleeping Pattern
    \item Irritability
    \item Changes in Appetite
    \item Concentration Difficulty
    \item Tiredness or Fatigue
    \item Loss of Interest in Sex
\end{itemize}

An example illustrating the structure of a single BDI-II item, which typically includes multiple statements describing varying levels and manifestations of that symptom:
\begin{quote}
\textbf{Item 16: Changes in Sleeping Pattern}
    \begin{enumerate}
        \item I have not experienced any change in my sleeping.
        \item I sleep somewhat more than usual.
        \item I sleep somewhat less than usual.
        \item I sleep a lot more than usual.
        \item I sleep a lot less than usual.
        \item I sleep most of the day.
        \item I wake up 1-2 hours early and can't get back to sleep.
    \end{enumerate}
\end{quote}
The complete lists and detailed descriptions for BDI-II Questionnaire \cite{beck1961inventory} are publicly available at: \url{https://naviauxlab.ucsd.edu/wp-content/uploads/2020/09/BDI21.pdf}
\end{appendices}

\end{document}